\documentclass{article} 

\usepackage{iclr2027_conference,times}

\usepackage[utf8]{inputenc}
\usepackage[T1]{fontenc}
\usepackage{hyperref}
\usepackage{url}
\usepackage{booktabs}
\usepackage{amsfonts}
\usepackage{amsmath}
\usepackage{amssymb}
\usepackage{nicefrac}
\usepackage{microtype}
\usepackage{xcolor}
\usepackage{graphicx}
\usepackage{enumitem}
\usepackage{multirow}
\usepackage{tabularx}
\usepackage{algorithm}
\usepackage{algpseudocode}
\usepackage{amsthm}
\newtheorem{proposition}{Proposition}
\hypersetup{
    colorlinks=true,
    linkcolor=purple,
    citecolor=blue,
    urlcolor=blue
}

\setlist[enumerate]{
    leftmargin=1.5em,
}

\renewcommand{\phi}{\varphi}

\newcommand{\argTopK}{\mathop{\mathrm{argTopK}}}

\title{Phase-MoE: A Co-Design to Bound the Expert Explosion in Block Diffusion Language Models}

\author{
  Van Hoan Trinh$^{1,2,}$\thanks{Correspondence to: \texttt{vanhoan.trinh@tum.de}, \texttt{vincent.paulinef@gmail.com}} \qquad 
  Vincent Pauline$^{1,2,3}$ \qquad 
  Stefan Bauer$^{1,2,3}$ \\[0.8ex]
  \normalfont $^1$Technical University of Munich \quad
  $^2$Helmholtz AI \quad
  $^3$Munich Center for Machine Learning
}

\iclrfinalcopy 

\begin{document}

\maketitle
\lhead{Preprint}
\begin{abstract}
Block diffusion language models (BDLMs) generate blocks autoregressively and use bidirectional attention to denoise the tokens within each block in parallel. A standard way to increase model capacity is to use a mixture of experts (MoE).
During block decoding, the router selects experts separately for each token. Although each token uses only a few experts, the tokens in a block can collectively activate most of the expert pool. This phenomenon is known as \textit{Expert Explosion}. Loading the weights of these experts from high-bandwidth memory (HBM) into on-chip SRAM can make decoding memory-bound. Under continuous batching, requests also differ in content and denoising phase, which further limits the reuse of expert weights across requests. We show that, even when each request uses few experts, requests decoded together can activate nearly all the routed experts in a layer.
In this work, we coordinate expert routing and request scheduling using a block's denoising phase, defined by its number of masked tokens. During training, \textit{Phase-Constrained MoE} restricts the experts available to the router by denoising phase, while keeping routing unrestricted during compute-bound prefill. At inference, the \textit{Phase Scheduler} groups requests at nearby denoising phases, allowing tokens from different requests to reuse the same expert weights. Under continuous batching, our recommended \textit{Phase-MoE (Top-128)} preserves generative quality while reducing distinct expert activations by 44.9\%, cutting MoE kernel latency by 31.8\%, and increasing end-to-end throughput by 7.3\% over unconstrained FCFS serving (12.8\% over matched-checkpoint FCFS); tightening the pool to \textit{Top-96} extends these gains to 56.2\%, 38.5\%, and 8.3\% (13.3\% over matched FCFS), respectively.
\end{abstract}

\section{Introduction}
\label{sec:introduction}
Block diffusion language models predict several tokens in a single denoising step. The cost of that step, however, depends on which parameters must be read from memory. In this work, we study this cost in mixture-of-experts models, where each token uses only a few experts but the tokens decoded together can collectively use most of them.

\textbf{Block Diffusion and Acceleration.} Autoregressive (AR) large language models dominate sequence generation, but their left-to-right causal dependency imposes a severe, memory-bound bottleneck during decoding~\citep{DBLP:conf/mlsys/PopeDCDBHXAD23, kwon2023efficient}, alongside fundamental limitations inherent to unidirectional causal generation, such as the reversal curse~\citep{DBLP:conf/iclr/BerglundTKBSKE24, DBLP:journals/corr/abs-2504-01928,DBLP:journals/corr/abs-2403-13799,DBLP:conf/emnlp/LuJLTZWXTC24}. Diffusion language models (DLMs) stand out as a compelling alternative, reformulating generation as an iterative denoising process over discrete variables (see Appendix~\ref{sec:bg_discrete_diffusion} for formal definitions and background)~\citep{pauline2025foundations,austin2021structured,hoogeboom2021argmax,campbell2022continuous,lou2023discrete,sahoo2024simple,Nie2025LargeLD,Gong2024ScalingDL,Bie2025LLaDA20SU,zhu2025llada}. To unite causal KV-caching efficiency with intra-block bidirectional decoding, Block Diffusion Language Models (BDLMs) serve as an effective paradigm~\citep{arriola2025block,fathi2025unifying}, often leveraging pre-trained AR initializations~\citep{Bie2025LLaDA20SU,Taga2026DiffusionGemmaTR,Wu2025FastdLLMVE,Cheng2025SDARAS}. By predicting multiple masked tokens simultaneously, BDLMs unlock parallel decoding capabilities. Recent research has focused on accelerating this iterative decoding through caching mechanisms, dynamic block sizing, and speculative verification~\citep{Wu2025FastdLLMVE,DBLP:journals/corr/abs-2505-22618, DBLP:journals/corr/abs-2606-26120,qi2026hierarchy,DBLP:journals/corr/abs-2507-18578,DBLP:journals/corr/abs-2509-26432}.

\textbf{The MoE Scaling.} To scale these architectures without incurring prohibitive computational costs, integrating Mixture-of-Experts (MoE) is imperative~\citep{jiang2024mixtral,du2022glam,zoph2022st,lepikhin2020gshard,shazeer2017outrageously,fedus2022switch}. 
Recent advances in large-scale LLMs have refined MoE routing via fine-grained experts, auxiliary-loss-free balancing, and expert-router coupling~\citep{dai2024deepseekmoe,wang2024auxiliary,lv2026coupling,guo2026advancing,lv2025autonomy}, demonstrating that careful sparsity management is critical for reasoning tasks~\citep{zhao2024sparse,abnar2025parameters,nakamura2026optimal}.

In the diffusion domain, MoE has been successfully applied to both continuous and discrete models—predominantly adopting token-level Top-$k$ routing—to accelerate convergence and increase parameter efficiency~\citep{Taga2026DiffusionGemmaTR,Bie2025LLaDA20SU,zhu2025llada,liu2025efficient,cheng2025diff}, largely overlooking the resulting inference-time memory traffic. Beyond standard token-choice selection, alternative routing paradigms, such as expert-choice routing, have also been explored across vision and language diffusion to leverage non-causal global context~\citep{zhang2026expert,sun2025ec,shi2025diffmoe}.

\textbf{The Expert Explosion.} Despite these advances, combining MoE with the parallel decoding of BDLMs triggers a system-level bottleneck known as \textit{Expert Explosion}. During AR next-token decoding, each step activates a bounded subset of experts. In contrast, parallel processing of $B$ tokens activates the union of their independently routed experts, spanning  a large part of the expert pool~\citep{Taga2026DiffusionGemmaTR,wei2026team,feng2026dmoe,chen2026dynamic}. This pushes inference into a High-Bandwidth Memory (HBM) bottleneck, where generation stalls on transferring parameters from memory~\citep{chen2026dynamic,williams2009roofline}, negating parallel decoding speedups. 

\textbf{The Continuous Batching Bottleneck.} Recent post-hoc mitigations include deploying inference heuristics like TEAM~\citep{wei2026team} and DES~\citep{chen2026dynamic}, or lightweight distillation like dMoE~\citep{feng2026dmoe}. They are designed exclusively for isolated, single-sequence execution. When extended to multi-sequence continuous batching~\citep{yu2022orca,kwon2023efficient,patel2024splitwise,agrawal2024taming,agrawal2023sarathi}, these methods encounter severe design trade-offs that we formalize in Section~\ref{sec:problem_formulation} and validate empirically in Section~\ref{subsec:competitor_comparison}, motivating a training-time resolution.

\textbf{Phase Heterogeneity.} Masked diffusion progresses through distinct denoising phases: early stages (high mask density) govern global semantic planning, while late stages (low mask density) focus on syntactic refinement~\citep{huang2025reinforcing,li2026plan}. Prior studies confirm that diffusion models exhibit pronounced temporal heterogeneity and shifting expert utilization across phases~\citep{park2024denoising,park2024switch,lee2024multi,balaji2022ediff}, alongside phase-dependent decoding dynamics across token confidence, convergence, and refinement oscillations~\citep{kim2025train,li2025diffusion,wang2026time}.

\textbf{Contributions.} To resolve the Expert Explosion under multi-sequence continuous batching, we propose an algorithm--system co-design that limits expert pool sizes during training and groups asynchronous requests by denoising phase at runtime:
\begin{enumerate}[leftmargin=*, noitemsep, topsep=2pt]
    \item \textbf{Formalization of the Continuous Batching Dilemma:} We analytically define the \textit{Expert Explosion} in MoE-based BDLMs and demonstrate that existing post-hoc routing mitigations face a fundamental dilemma under multi-sequence temporal and semantic heterogeneity (Section~\ref{sec:problem_formulation}).
    \item \textbf{Phase-Constrained MoE:} We introduce a training-time architectural guarantee that explicitly bounds candidate expert subsets to specific denoising phases via a novel soft-to-hard optimization curriculum, while isolating compute-bound prefill (Section~\ref{sec:phase_constrained_moe}).
    \item \textbf{Phase Scheduling:} We group requests at nearby denoising phases so they can reuse expert weights. When a request has missed more than a prescribed number of denoising dispatches, the next denoising batch includes the longest-waiting request (Section~\ref{sec:phase_aware_scheduling}).
    \item \textbf{Breaking the Memory--Accuracy Trade-off:} In continuous batching benchmarks, our recommended \textit{Phase-MoE (Top-128)} reduces unique expert activations by 44.9\%, cuts MoE kernel latency by 31.8\%, and increases end-to-end throughput by 7.3\% over unconstrained FCFS serving (12.8\% over matched-checkpoint FCFS); tightening the pool to \textit{Top-96} extends these gains to 56.2\%, 38.5\%, and 8.3\% (13.3\%), respectively (Section~\ref{sec:experiments}).
\end{enumerate}

\section{Problem Formulation: The Continuous Batching Dilemma}
\label{sec:problem_formulation}

Block diffusion language models (BDLMs) generate a sequence one block at a time and denoise the $B$ tokens within each block in parallel~\citep{Bie2025LLaDA20SU,arriola2025block,fathi2025unifying,Taga2026DiffusionGemmaTR,Wu2025FastdLLMVE,Cheng2025SDARAS}. We consider a block diffusion language model served with continuous batching~\citep{yu2022orca,kwon2023efficient}. At each decoding step, the batch contains $B_{\mathrm{step}}$ requests, each contributing one block of $B$ tokens (see Appendix~\ref{app:background} for background on block diffusion). We study how the choice of experts for these tokens affects the cost of a decoding step.

\textbf{Expert Explosion.}
Consider first the block associated with a single request $m$. In a layer with $N$ routed experts, let $\mathcal S_{m,i}$ denote the set of $k$ experts selected for token $i$. An expert selected by several tokens can use the same weights for all of them. Following~\citet{chen2026dynamic} and~\citet{oncescu2025opportunistic}, we model the cost of applying an expert to $n>0$ tokens as $c_{\mathrm{mem}}+n\,c_{\mathrm{comp}}$, where $c_{\mathrm{mem}}$ is the cost of loading its weights from high-bandwidth memory (HBM) into on-chip SRAM, and $c_{\mathrm{comp}}$ is the cost of evaluating it on one token. Summing over the experts selected for the block gives
\begin{equation}
    T_{\mathrm{MoE}}(m)
    \approx c_{\mathrm{mem}}\,|\mathcal U_m| + c_{\mathrm{comp}}\,Bk,
    \qquad
    \mathcal U_m = \bigcup_{i=1}^{B}\mathcal S_{m,i}.
\end{equation}

For a single autoregressive token, $|\mathcal U_m|=k$. The same $k$ experts can serve an entire denoising block if every token selects them. In practice, different tokens may select different experts, so a single block can require loading a large fraction of the expert pool. This effect is known as \textit{Expert Explosion}~\citep{chen2026dynamic}. For example, \citet{Taga2026DiffusionGemmaTR} report that DiffusionGemma uses an average of 84 distinct experts per layer for a 256-token block, compared with eight for a single autoregressive token in Gemma~4.

\textbf{Expert sharing under continuous batching.}
One way to reduce the cost of decoding a block is to restrict the set of experts used by its tokens. DES selects a shared set of experts for each sequence~\citep{chen2026dynamic}, TEAM exploits overlap in expert selection across tokens and denoising steps~\citep{wei2026team}, and dMoE learns to route at the block level through distillation~\citep{feng2026dmoe}. When several requests are decoded together, the saving in memory traffic depends on how much their expert sets overlap. In particular, if each request $m$ uses a set $\mathcal U_m$ of at most $r$ experts, the number of distinct experts used by the batch satisfies
\begin{equation}
    U = \left|\bigcup_{m=1}^{B_{\mathrm{step}}}\mathcal U_m\right|
    \leq \min\!\left(N,\,rB_{\mathrm{step}}\right).
\end{equation}
Thus, even a small per-request budget can activate nearly all $N$ experts in a sufficiently large batch.

In continuous batching, requests enter and leave the batch at different times and can therefore be served at different denoising phases~\citep{yu2022orca,kwon2023efficient}. We define the denoising phase $\phi_m\in\{0,\ldots,B\}$ of request $m$ as the number of tokens still masked in its current block (Section~\ref{subsec:architectural_formulation}). The corresponding mask density is $\phi_m/B\in[0,1]$. At high mask density, a denoising step tends to establish the broad content of the block, whereas at low mask density it tends to refine its local structure~\citep{huang2025reinforcing,li2026plan}. The experts favoured by the router can change accordingly. Expert selection also depends on the prompt, so two requests at the same phase may still use different experts.

A shared pool of $r$ experts would ensure $U\leq r$ for any batch size. Imposing such a pool after training, however, requires changing some routing decisions whenever requests would otherwise use more than $r$ experts. This motivates our approach: we train the router to select from a pool associated with each denoising phase, then group requests by phase at inference. Requests in the same phase can thus share a pool while their tokens retain the freedom to select different experts within it.

\begin{figure}[t]
    \centering
    \includegraphics[width=\textwidth]{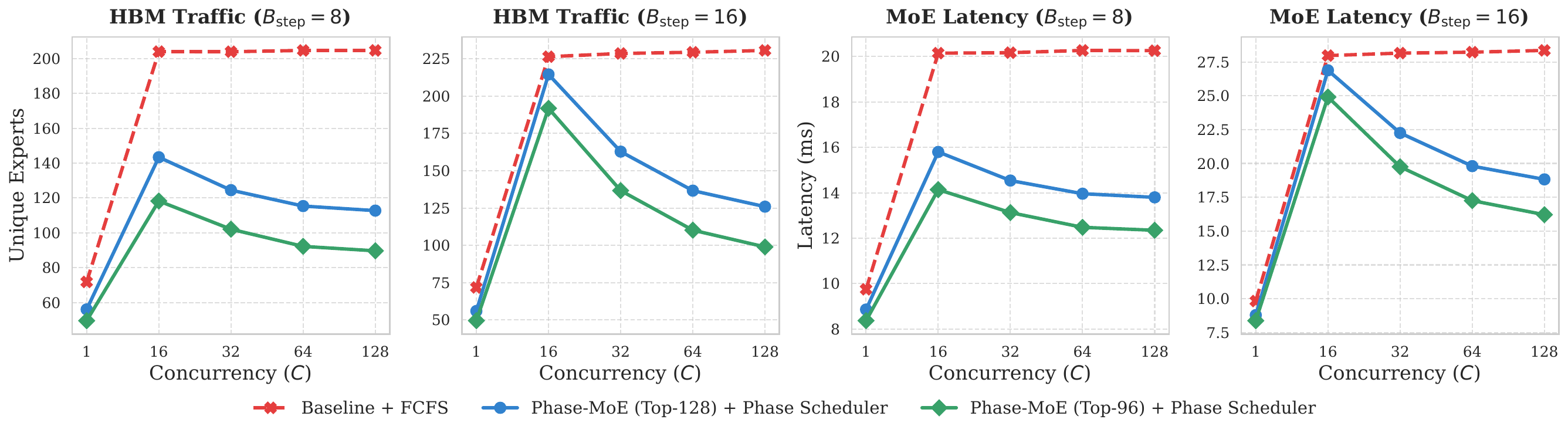}
    \caption{\textbf{Expert usage and MoE latency under continuous batching.}
    We compare standard first-come, first-served decoding (\textit{Baseline + FCFS}) with \textit{Phase-MoE + Phase Scheduler} for $C\in\{1,16,32,64,128\}$ concurrent requests and step batch size settings $B_{\mathrm{step}}\in\{8,16\}$.
    The left panels show the number $U$ of distinct routed experts used per layer and step. The right panels show the mean MoE kernel latency during block decoding. At high concurrency, the Phase Scheduler groups requests that can draw on the same candidate pool, reducing both expert usage and kernel latency. Figure~\ref{fig:appendix_full_scaling_2x4} gives the full results.}
    \label{fig:front_facing_scaling}
\end{figure}

In our experiments with $N=256$ experts, standard serving uses approximately 74 distinct experts for a single request. At $B_{\mathrm{step}}=16$, this number exceeds 225. Thus, although one request uses less than a third of the expert pool, a step with 16 requests can use nearly all of it. Figure~\ref{fig:front_facing_scaling} shows how this growth in expert usage is reflected in MoE kernel latency.

\textbf{The routing trade-off under continuous batching.}
Consider a post-hoc routing rule that limits each request to $r$ experts per layer. Choosing a separate pool for each request can require loading most of the experts in a layer. Choosing one pool for the batch can exclude experts that individual requests would otherwise use, at a cost in generation quality.

This trade-off motivates learning which experts to share during training. We train the router to select from a pool associated with each denoising phase (Section~\ref{sec:phase_constrained_moe}). At inference, requests in the same phase can then be batched together while each token retains its learned choice of experts within that pool. In Section~\ref{subsec:competitor_comparison}, we show that this approach reduces the number of active experts and MoE kernel latency while maintaining competitive generation quality.

\section{Training-Time Guarantee: Phase-Constrained MoE}
\label{sec:phase_constrained_moe}

Our aim is to limit the number of distinct experts used by requests at the same denoising phase, while allowing the router to select experts according to the content of each token. We introduce this constraint during training. We first give the router a separate set of expert biases for each phase, then prune the candidate experts available at each denoising phase.

\subsection{Phase-Dependent Routing and Phase~0 Isolation}
\label{subsec:architectural_formulation}

For a request $m$ with a denoising phase $\phi_m$, all tokens in the block share the same phase $\phi_m$ at a given step. Since several tokens can be revealed in parallel, $\phi_m$ may decrease by more than one between successive steps.

Following~\citet{wang2024auxiliary}, we add an expert-specific bias to the gating score before selecting the top-$k$ experts. Here we allow this bias to depend on the denoising phase. Let $M\in\mathbb{R}^{(B+1)\times N}$ be the matrix of biases, where $M_{\phi,j}$ corresponds to the bias of expert $j$ at denoising phase $\phi$. We denote its phase~0 row by $M_{0,:}\in\mathbb{R}^{1\times N}$ and its active-denoising submatrix (rows $\phi\in\{1,\ldots,B\}$) by $M_{>0,:}\in\mathbb{R}^{B\times N}$. Let $\mathcal C_\phi\subseteq\{1,\ldots,N\}$ be the set of candidate experts at that phase. Given the original gating score $s_{j,i}$ of expert $j$ for token $i$ in request $m$, the router selects
\begin{equation}
    \mathcal S_i
    = \argTopK_{j\in\mathcal C_{\phi_m}}
      \left(s_{j,i}+M_{\phi_m,j},\,k\right).
\end{equation}

Initially, all $N$ experts are eligible at every phase, and the biases influence which experts are preferred. After pruning, a denoising phase $\phi>0$ retains a pool of $r_\phi=|\mathcal C_\phi|\geq k$ candidates. Tokens at this phase can still select different experts, but their selections all lie in $\mathcal C_\phi$. Thus, a batch of requests at phase $\phi$ activates at most $r_\phi$ distinct experts in this layer, regardless of the number of requests. For a batch containing several phases, the corresponding bound is the size of the union of their candidate pools.

\textbf{Phase~0 isolation.}
We reserve $\phi=0$ for fully revealed blocks processed during prefill or context commitment. Our treatment of this phase is motivated by the different costs of prefill and decoding observed in autoregressive serving~\citep{patel2024splitwise,agrawal2024taming,agrawal2023sarathi}. Prefill processes many tokens together and is typically compute-bound. During iterative denoising, each selected expert may serve only a few tokens, in which case loading its weights can dominate the computation (Appendix~\ref{subsec:bg_mask_density}). We therefore prune only the rows corresponding to $\phi>0$. At phase~0, we keep $\mathcal C_0=\{1,\ldots,N\}$, so the router can select its $k$ experts from the entire pool.

\subsection{Soft-to-Hard Optimization Curriculum}
\label{subsec:two_stage_optimization}

Enforcing strict phase-bounded routing immediately upon initialization causes substantial degradation in performance (see Appendix~\ref{app:ablation_curriculum}). We mitigate this via a two-stage curriculum that smoothly localizes expert utility before locking the architectural constraints. Let $L \in \mathbb{N}^{B \times N}$ be the aggregated token load over a micro-batch, where $L_{\phi, j} = \sum_{i: \phi_i = \phi} \mathbf{1}\{j\in\mathcal S_i\}$ denotes the count of tokens at phase $\phi \in \{1, \dots, B\}$ routed to expert $j$.

\textbf{Stage 1: Soft Shaping.} We update $M_{>0,:}$ via a leaky integrator driven by two competing forces: a load-balancing push ($\lambda_{\mathrm{lb}}$) to prevent expert saturation, and a phase-specialization pull ($\lambda_{\mathrm{spec}}$) to attract experts to specific temporal phases (see Appendix~\ref{app:ablation_push_pull} for an ablation of $\lambda$ values):
\begin{equation}
\Delta M_{\phi, j} = -\lambda_{\mathrm{lb}} \mathrm{sgn}(L_{\phi, j} - \bar{L}_{\phi, \cdot}) + \lambda_{\mathrm{spec}} \mathrm{sgn}(L_{\phi, j} - \bar{L}_{\cdot, j})
\end{equation}
where $\bar{L}_{\phi, \cdot} = \frac{1}{N}\sum_{j=1}^N L_{\phi, j}$ is the average token load across all experts at phase $\phi$, and $\bar{L}_{\cdot, j} = \frac{1}{B}\sum_{\phi=1}^B L_{\phi, j}$ is the average load across all active denoising phases for expert $j$. The first term lowers the bias of an expert whose load exceeds the average for that phase, while the second raises its bias at phases where it receives more tokens than it does on average across phases. To bias contiguous denoising phases to share overlapping expert pools, we smooth the updated biases independently for each expert along the phase dimension. Letting $M_{>0, j}, \Delta M_{>0, j} \in \mathbb{R}^B$ denote column $j$ of $M_{>0,:}$ and $\Delta M_{>0,:}$, respectively, we compute for each expert $j$:
\begin{equation}
    \widetilde{M}_{>0, j} = (M_{>0, j} + \Delta M_{>0, j}) \ast \mathcal{G}_\sigma,
\end{equation}
where $\mathcal{G}_\sigma$ is a Gaussian smoothing kernel, and $\widetilde{M}_{>0,:} \in \mathbb{R}^{B \times N}$ denotes the resulting smoothed bias submatrix with columns $\widetilde{M}_{>0, j}$. A bias learned at one phase also influences that expert's ranking at nearby phases. This encourages overlap between their candidate pools when the scheduler batches requests at similar mask densities (Appendix~\ref{app:ablation_blur}).
Finally, we obtain the updated active-phase bias submatrix $M_{>0,:}$ for the next step by applying masked double mean-centering to $\widetilde{M}_{>0,:}$ over its rows and columns; refer to Appendix~\ref{app:routing_dynamic} for mathematical justification and Appendix~\ref{app:ablation_centering} for empirical validation.

\textbf{Stage 2: Hard Pruning.} At the end of Soft Shaping, we retain the $r_\phi = K_{\mathrm{hard}} \ll N$ experts with the largest biases at each denoising phase
$\phi \in \{1,\ldots,B\}$. We denote the resulting candidate
pool by $\mathcal{C}_\phi$ and set the biases of the remaining
experts to $-\infty$.
\begin{equation}
\mathcal{C}_\phi = \argTopK_{j \in \{1, \dots, N\}} (M_{\phi, j}, K_{\mathrm{hard}}), \quad M_{\phi, j} \leftarrow \begin{cases} M_{\phi, j}, & j \in \mathcal{C}_\phi \\ -\infty, & \text{otherwise} \end{cases} \quad (\forall \phi \in \{1, \dots, B\})
\end{equation}

We keep these pools fixed throughout continued pretraining and supervised fine-tuning. Within each pool, we continue to update the load-balancing biases and train the expert feed-forward networks on the tokens routed to them. Section~\ref{subsec:experimental_setup} gives the training details, and Appendix~\ref{app:extended_experiment} reports how tokens are distributed among the retained experts.

\section{Inference-Time Execution: Phase Scheduling}
\label{sec:phase_aware_scheduling}

\begin{figure}[t]
\centering
\includegraphics[width=\linewidth]{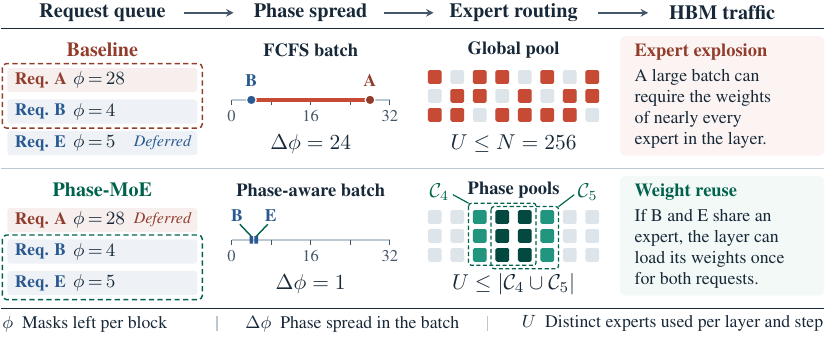}\par
\caption{\textbf{Expert sharing under continuous batching.}
Both rows show the same queue in arrival order. Requests A, B and E have $28$, $4$ and $5$ masks left, respectively. The dashed boxes mark the two requests each scheduler selects.
\textbf{Top.} First-come, first-served (FCFS) scheduling selects A and B ($\Delta\phi=28-4=24$) and defers E. Each token can be routed to any of the $N=256$ experts. For large batches, the number $U$ of distinct experts used can approach $N$ (\emph{Expert Explosion}). Reading their weights from HBM can then limit throughput.
\textbf{Bottom.} The Phase Scheduler (Section~\ref{sec:phase_aware_scheduling}) selects the pair with the smallest phase spread, B and E ($\Delta\phi=5-4=1$), and defers A. In Phase-MoE, Gaussian smoothing of the biases $M_{>0,:}$ during training (Section~\ref{sec:phase_constrained_moe}, Figure~\ref{fig:bias_evolution}) favours overlap between the candidate pools $\mathcal C_4$ and $\mathcal C_5$ (dashed outlines). The two blocks can thus share the cost of reading the weights of the experts they use in common.}
\label{fig:phase_moe_system_overview}
\end{figure}

\begin{algorithm}[t]
\caption{Phase Scheduler}
\label{alg:phase_aware_scheduler}
\begin{algorithmic}[1]
\small 
\Require Active request pool $\mathcal{P}$, execution batch size $B_{\mathrm{step}}$, starvation threshold $\tau$
\State $\mathcal{Q}_{\text{comp}}, \mathcal{Q}_{\text{dec}} \gets \text{Partition}(\mathcal{P})$ \Comment{Separate Phase $\phi=0$ (compute) and Phase $\phi>0$ (memory)}
\If{$\mathcal{Q}_{\text{comp}} \neq \emptyset$}
    \State \Return $\mathcal{Q}_{\text{comp}}[:B_{\mathrm{step}}]$ \Comment{Strict priority for compute-bound prefill/commit}
\EndIf
\State $\mathcal{S}_{\text{starved}} \gets \{m \in \mathcal{Q}_{\text{dec}} \mid t_{m, \mathrm{wait}} > \tau\}$
\State $m^* \gets \arg\max_{m \in \mathcal{S}_{\text{starved}}} (t_{m, \mathrm{wait}})$ if $\mathcal{S}_{\text{starved}} \neq \emptyset$ else $\text{null}$ \Comment{Identify the most starved request}
\State Sort $\mathcal{Q}_{\text{dec}}$ in ascending order by denoising phase $\phi_m$
\State $b \gets \min(|\mathcal{Q}_{\text{dec}}|, B_{\mathrm{step}})$ \Comment{Adjust for under-filled queue}
\State $\mathcal{W} \gets \{ W \subseteq \mathcal{Q}_{\text{dec}} \mid W \text{ is contiguous in } \mathcal{Q}_{\text{dec}}, |W|=b, \text{ and } (m^* \in W \text{ if } m^* \text{ exists}) \}$
\State $\mathcal{E} \gets \arg\min_{W \in \mathcal{W}} (\max_{m \in W} \phi_m - \min_{m \in W} \phi_m)$ \Comment{Select batch minimizing phase spread $\Delta\phi$}
\For{$m \in \mathcal{Q}_{\text{dec}}$} \Comment{Update wait times}
    \State $t_{m, \mathrm{wait}} \gets 0 \text{ if } m \in \mathcal{E} \text{ else } t_{m, \mathrm{wait}} + 1$
\EndFor
\State \Return $\mathcal{E}$
\end{algorithmic}
\end{algorithm}

Under FCFS scheduling, requests at different denoising phases can be served in the same step and thus have few experts in common. To exploit the overlap between neighbouring candidate pools encouraged by Gaussian smoothing during training (Section~\ref{subsec:two_stage_optimization}), we introduce the \textit{Phase Scheduler} (Algorithm~\ref{alg:phase_aware_scheduler}). At each denoising step, we sort requests by denoising phase (i.e., the number of masks remaining in their blocks) and use a sliding window to group requests at nearby phases (Figure~\ref{fig:phase_moe_system_overview}).

\subsection{Priority Queuing by Denoising Phase}
\label{subsec:disaggregated_queuing}
At each scheduling step, we divide the active requests in $\mathcal P$ into two queues according to the denoising phase of their current block (Section~\ref{subsec:architectural_formulation}).
\begin{itemize}[leftmargin=*, noitemsep, topsep=2pt]
\item \textbf{Prefill and block commitment ($\phi_m=0$).}
The queue $\mathcal Q_{\mathrm{comp}}$ contains requests whose prompt is being processed or whose fully denoised block is being written to the cache. These passes are typically compute-bound. The router adds the phase~0 biases $M_{0,:}$ to each token's gating scores and selects its $k$ experts from the full pool of $N$ experts.
\item \textbf{Denoising ($\phi_m>0$).}
The queue $\mathcal Q_{\mathrm{dec}}$ contains requests whose current block still has masked tokens. For each token, the router selects $k$ experts from $\mathcal C_{\phi_m}$. With few tokens per expert, loading weights from HBM can make the MoE layer memory-bound.
\end{itemize}
Whenever $\mathcal Q_{\mathrm{comp}}$ is nonempty, the scheduler takes the next batch entirely from this queue, up to $B_{\mathrm{step}}$ requests. Otherwise, it forms a batch from $\mathcal Q_{\mathrm{dec}}$. In our experiments, phase~0 batches were infrequent relative to denoising batches (Appendix~\ref{subsec:app_compute_memory_queues}).

\subsection{Sliding-Window Scheduling by Denoising Phase}
\label{subsec:sliding_window_dispatch}
To form a denoising batch, we sort the requests in $\mathcal Q_{\mathrm{dec}}$ by their denoising phase $\phi_m$, the number of masked tokens remaining in the current block. We consider each window of $b=\min(B_{\mathrm{step}},|\mathcal Q_{\mathrm{dec}}|)$ consecutive requests in this order. Among the eligible windows, we select a batch $\mathcal E$ with the smallest phase spread,
\[
\Delta\phi(\mathcal E)
= \max_{m\in\mathcal E}\phi_m-\min_{m\in\mathcal E}\phi_m.
\]
When $\Delta\phi(\mathcal E)=0$, all requests share one pool, so the batch uses at most $K_{\mathrm{hard}}$ experts per layer. For a narrow window, the bound remains close to $K_{\mathrm{hard}}$ when neighbouring candidate pools overlap strongly (Appendix~\ref{app:formal_bound_derivation}).

\textbf{Starvation mitigation.}
A request can be passed over repeatedly if few other requests are at a similar phase. We count the consecutive denoising dispatches missed by each request and set
\[
\tau=\max\!\left(\tau_0,\,
2\left\lfloor\frac{|\mathcal Q_{\mathrm{dec}}|}{B_{\mathrm{step}}}\right\rfloor\right),
\]
where $\tau_0$ is the minimum threshold. If the longest-waiting request has missed more than $\tau$ dispatches, we select a window of minimum phase spread among those containing that request. Otherwise, all windows are eligible. Appendix~\ref{app:full_batching_results} reports the observed phase spreads, scheduling overhead and request completion times.

\section{Experiments}
\label{sec:experiments}

\begin{figure}[t]
\centering
\includegraphics[width=\linewidth]{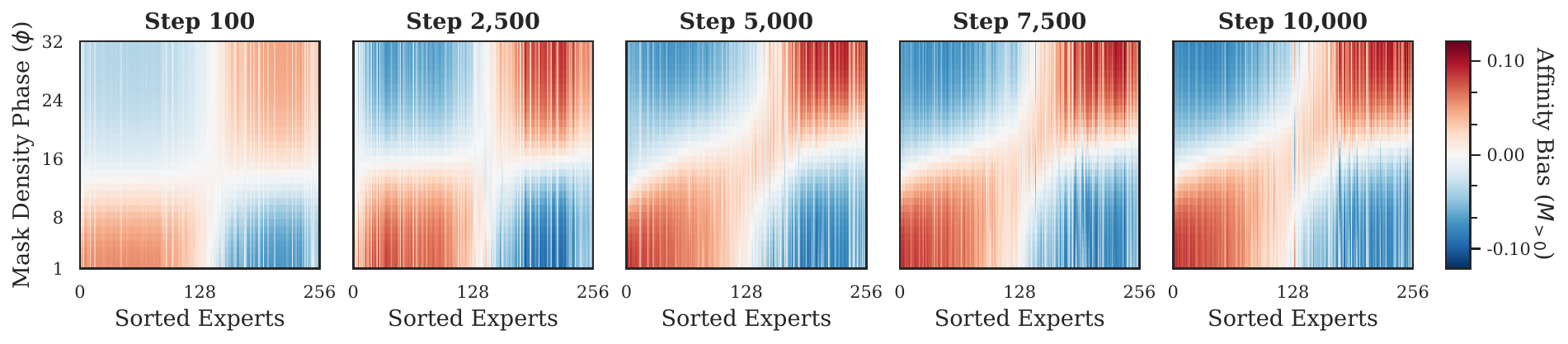}
\caption{\textbf{Routing biases during soft shaping.} Each panel shows $M_{>0,:}$ at one of five training steps between $100$ and $10{,}000$. Rows correspond to denoising phases and columns to sorted experts. The diagonal bands that emerge during training indicate that neighbouring phases assign positive biases to similar sets of experts. Section~\ref{subsec:two_stage_optimization} gives the load-balancing and specialisation terms used to update $M_{>0,:}$.}
\label{fig:bias_evolution}
\end{figure}

Comparisons across diffusion language models can reflect differences in training schedules and post-training procedures~\citep[e.g.,][]{Bie2025LLaDA20SU}. To isolate the effect of phase-dependent routing on expert use and generation quality, we train the Phase-MoE variants and the unconstrained baseline from the same checkpoint with the same data and token budget. We then compare our routing and scheduling method with existing approaches under continuous batching, where requests can differ in prompt and denoising phase.

\subsection{Experimental Setup}
\label{subsec:experimental_setup}

\textbf{Initialisation and training.}
We initialise all three variants from the same autoregressive checkpoint, \texttt{Ling-mini-2.0}~\citep{team2025every}, and use the same training data and token budget for each. We continue pretraining on 10 billion tokens from SmolLM-Corpus~\citep{benallal2024smollmcorpus}, then perform supervised fine-tuning on 2 billion tokens from OpenHermes~2.5~\citep{teknium2023openhermes25}. Figure~\ref{fig:bias_evolution} shows how the Phase-MoE routing biases evolve early in continued pretraining. Appendix~\ref{app:experimental_setup_full} gives the hardware and training hyperparameters.

\textbf{Model configurations.} 
We compare three models with a block size of $B=32$. During denoising, all three route each token to $k=8$ experts per MoE layer. The \textit{Baseline} selects these experts from the full pool of $256$, while \textit{Phase-MoE} selects them from a phase-specific pool of $128$ (\textit{Top-128}) or $96$ (\textit{Top-96}). Appendix~\ref{sec:ablation_studies} reports ablations on block size ($B=16,64$), pool size ($K_{\mathrm{hard}}=64$), phase~0 isolation and the training curriculum.

\begin{figure}[t]
\centering
\includegraphics[width=\linewidth]{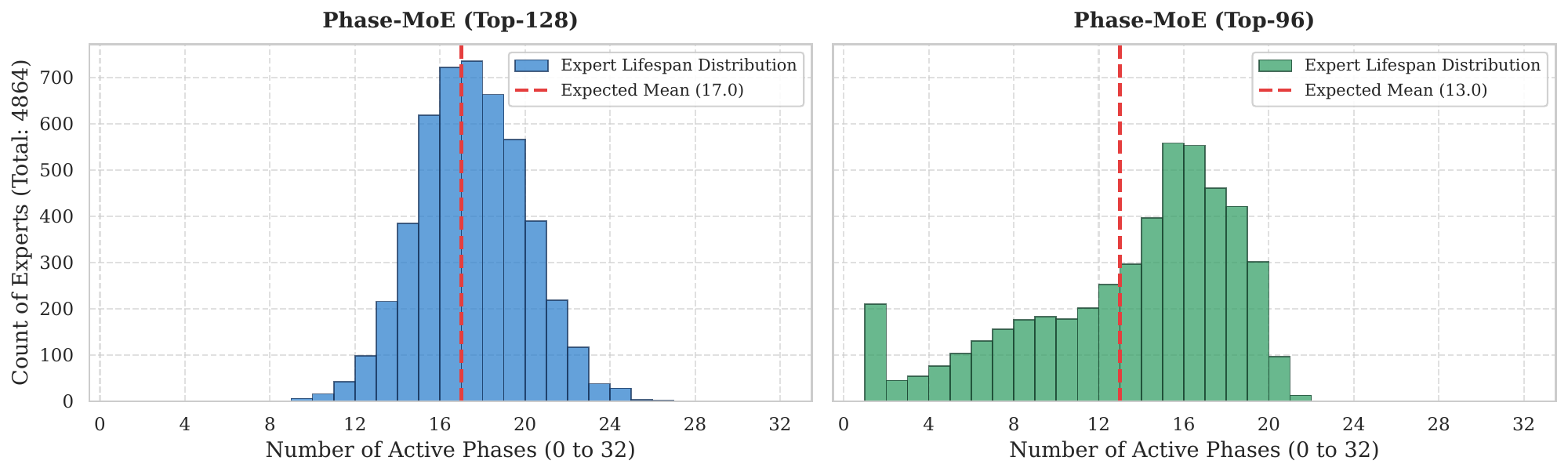}
\caption{\textbf{Distribution of active expert lifespans across denoising phases.} Active phase count per expert ($N=256$, across all 19 MoE layers, total 4,864 experts) under hard pruning for \textit{Top-128} (\textit{left}) and \textit{Top-96} (\textit{right}). Dashed red lines mark theoretical expected means ($1 + \frac{K_{\mathrm{hard}}}{N} \cdot B$).}
\label{fig:expert_lifespan_distribution}
\end{figure}

\textbf{Expert lifespan after pruning.}
We define an expert's lifespan as the number of phases in which it is eligible for routing. Figure~\ref{fig:expert_lifespan_distribution} shows that no expert is eligible at every phase in either Phase-MoE variant. In the routing audit, every expert eligible for denoising received denoising tokens, while the $210$ experts eligible only at phase~0 in \textit{Top-96} received tokens during prefill or block commitment. This confirms zero dead experts across all 4,864 layer-expert instances (Table~\ref{tab:expert_routing_audit}, Appendix~\ref{app:extended_experiment}).

\subsection{Generative Benchmark Performance}
\label{subsec:benchmark_performance}

We evaluate knowledge on ARC-Challenge, ARC-Easy~\citep{clark2018think} and MMLU~\citep{hendrycks2020measuring}, and commonsense reasoning on HellaSwag~\citep{zellers2019hellaswag} and PIQA~\citep{bisk2020piqa}. We use GSM8K for mathematical reasoning~\citep{cobbe2021training}, HumanEval for code generation~\citep{chen2021evaluating} and IFEval for instruction following~\citep{zhou2023instruction}.
\begin{table}[htbp]
\centering
\caption{\textbf{Generative Benchmark Performance.} Comparison of the unconstrained baseline against Phase-MoE variants under our controlled 12B-token curriculum. The official \texttt{llada2.0-mini-preview} checkpoint ($>100$B CPT tokens + DPO/RL + confidence loss) is shown as an external frontier reference.}
\label{tab:benchmark_results}
\resizebox{\textwidth}{!}{
\begin{tabular}{lcccccccc}
\toprule
& \multicolumn{3}{c}{\textbf{Knowledge}} & \multicolumn{2}{c}{\textbf{Reasoning}} & \textbf{Math} & \textbf{Coding} & \textbf{Alignment} \\
\cmidrule(lr){2-4} \cmidrule(lr){5-6} \cmidrule(lr){7-7} \cmidrule(lr){8-8} \cmidrule(lr){9-9}
\textbf{Model Configuration} & \textbf{ARC-C} & \textbf{ARC-E} & \textbf{MMLU} & \textbf{He-Swag} & \textbf{PIQA} & \textbf{GSM8K} & \textbf{HumEval} & \textbf{IFEval} \\
\midrule
\texttt{llada2.0-mini-preview} & 0.892 & -- & 0.725 & 0.740 & 0.843 & 0.890 & 0.805 & 0.625 \\
\midrule
Baseline ($B=32$) & 0.861 & 0.959 & 0.666 & 0.632 & 0.801 & 0.588 & 0.602 & 0.543 \\
Phase-MoE (Top-128) & 0.845 & 0.946 & 0.631 & 0.615 & 0.788 & 0.553 & 0.570 & 0.493 \\
Phase-MoE (Top-96) & 0.834 & 0.933 & 0.620 & 0.594 & 0.781 & 0.524 & 0.531 & 0.468 \\
\bottomrule
\end{tabular}
}
\end{table}

We train the unconstrained baseline and both Phase-MoE variants from the same \texttt{Ling-mini-2.0} checkpoint with the same data and optimisation settings. LLaDA2.0 uses more than 100 billion tokens for continued pretraining, and its post-training procedure includes direct preference optimisation and auxiliary confidence losses~\citep{Bie2025LLaDA20SU}. Adapting \texttt{llada2.0-mini-preview} directly would confound the effects of post-training distribution shift with those of the routing constraints. Such an adaptation is beyond the scope of this work (see Appendix~\ref{app:ablation_justification}).

We treat the candidate pool size $K_{\mathrm{hard}}$ as a tunable deployment parameter governing the memory--accuracy tradeoff. Our recommended primary configuration, \textbf{Phase-MoE (Top-128)}, scores 1.3 to 3.5 percentage points (pp) below the unconstrained baseline on seven of the eight standalone benchmarks. For bandwidth-limited inference, \textit{Top-96} fetches fewer experts per step but scores lower on GSM8K and HumanEval (Tables~\ref{tab:benchmark_results} and~\ref{tab:appendix_continuous_batching_full}).

\subsection{Comparison of Routing Methods under Continuous Batching}
\label{subsec:competitor_comparison}

\begin{figure}[htbp]
\centering
\includegraphics[width=\textwidth]{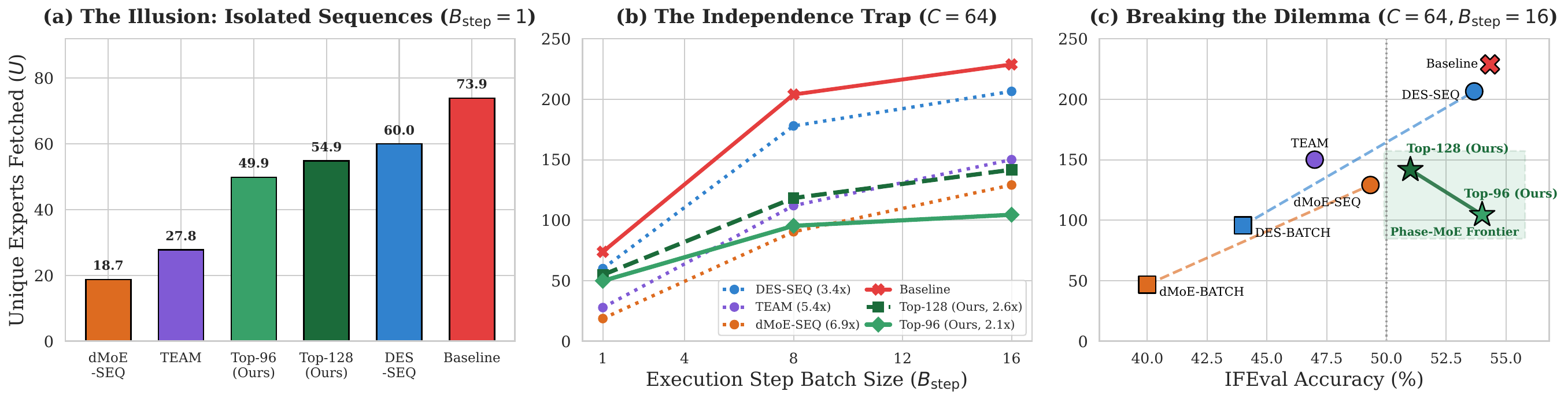}
\caption{\textbf{The Continuous Batching Dilemma.} We compare Phase-MoE (\textit{Top-128} and \textit{Top-96}) with DES, TEAM and dMoE across step batch sizes at a fixed concurrency of $C=64$.
\textbf{(a)} Mean number $U$ of distinct experts used per layer with one request per step, $B_{\mathrm{step}}=1$.
\textbf{(b)} As $B_{\mathrm{step}}$ increases from $1$ to $16$, $U$ grows by a factor of $\approx3$--$7$ for the three post-hoc methods with per-request routing and $\approx 2.5$ for Phase-MoE.
\textbf{(c)}
For DES and dMoE, a shared pool (\textit{-BATCH}) reduces $U$ at a cost in IFEval accuracy when $B_{\mathrm{step}}=16$. With per-sequence routing (\textit{-SEQ} and TEAM), $U$ grows with batch size (Appendix~\ref{subsec:app_team_tautology}). With the Phase Scheduler, \textit{Top-128} and \textit{Top-96} both exceed $50\%$ on the IFEval subsample at $U=141.7$ and $104.5$, respectively, versus $228.8$ for the unconstrained FCFS baseline. Appendix~\ref{app:competitor_comparison_full} gives the full results. 
}
\label{fig:competitor_dilemma_1x3}
\end{figure}

We now study how batching affects the number of active experts and the quality of the generated text. We compare Phase-MoE with DES-Vote~\citep{chen2026dynamic}, TEAM~\citep{wei2026team} and dMoE~\citep{feng2026dmoe} on a mixed workload with $C=64$ concurrent requests. For each post-hoc method, we apply its routing rule to each request separately (\textit{-SEQ}) or to the whole batch (\textit{-BATCH}).

\textbf{Single-sequence decoding.}
With one request per step, all tokens share a block context and denoising phase. dMoE-SEQ selects experts for the block, and TEAM encourages reuse across its tokens. Both use fewer experts than either Phase-MoE variant, which allows each token to select its own experts within the phase pool (Figure~\ref{fig:competitor_dilemma_1x3}a). Appendix~\ref{app:competitor_comparison_full} reports the routing overhead.

\textbf{The continuous batching dilemma.}
With per-sequence routing, the batch uses the union of the experts selected by its requests. For dMoE-SEQ, the mean number of distinct experts grows nearly sevenfold as the batch grows from one to sixteen requests per step. At sixteen requests, sharing one pool across the batch more than halves the expert count, but lowers accuracy on the IFEval subsample by $9.3$ percentage points. We observe the same trade-off for DES (Figure~\ref{fig:competitor_dilemma_1x3}b,c).

\textbf{Phase routing and scheduling.}
Phase-MoE groups requests whose learned expert pools overlap with negligible CPU scheduling overhead ($\le 0.05$~ms vs.\ $3$--$9$~ms for post-hoc routing; Table~\ref{tab:competitor_hardware}). At sixteen requests per step ($B_{\mathrm{step}}=16$), both \textit{Top-128} and \textit{Top-96} occupy the high-accuracy, bounded-$U$ frontier---outperforming DES-SEQ and TEAM on expert fetches while avoiding the IFEval collapse of DES-BATCH and dMoE-BATCH (Figure~\ref{fig:competitor_dilemma_1x3}c). Giving the post-hoc methods the same scheduler still leaves this trade-off unresolved: expert use grows with batch size under per-sequence routing, and batch-wide routing lowers IFEval accuracy for DES and dMoE (Appendix~\ref{subsec:app_competitor_pa_matched}, Table~\ref{tab:competitor_pa_matched}).

\subsection{MoE Kernel Performance under Continuous Batching}
\label{subsec:continuous_batching}

We extend the single-sequence measurements in Appendix~\ref{app:extended_experiment} by varying both the number of concurrent requests $C$ and the number of requests decoded per step $B_{\mathrm{step}}$. Using a separate multi-domain continuous-batching sweep (see Appendix~\ref{subsec:app_mixed_workload_setup} for workload construction), we compare first-come, first-served (FCFS) and Phase Scheduler (PS) dispatch for the unconstrained baseline and both Phase-MoE variants. We report the mean number of distinct experts used per layer and step ($U$) and the mean MoE kernel latency.

\begin{table}[htbp]
\centering
\small
\caption{\textbf{Continuous Batching Simulation Results} ($B_{\mathrm{step}}=8$, expert pool $N=256$). Comparison of Baseline and Phase-MoE variants across request concurrencies ($C \in \{16, 32, 64, 128\}$) under FCFS and Phase Scheduler (PS) dispatch. \textit{Experts} ($U$) is the average number of experts fetched from HBM per step, \textit{Latency} is the mean MoE kernel time in milliseconds (See Table~\ref{tab:appendix_continuous_batching_full} for full results).}
\label{tab:continuous_batching_compact}
\resizebox{\textwidth}{!}{
\begin{tabular}{llcccccccc}
\toprule
& & \multicolumn{2}{c}{\textbf{$C=16$}} & \multicolumn{2}{c}{\textbf{$C=32$}} & \multicolumn{2}{c}{\textbf{$C=64$}} & \multicolumn{2}{c}{\textbf{$C=128$}} \\
\cmidrule(lr){3-4} \cmidrule(lr){5-6} \cmidrule(lr){7-8} \cmidrule(lr){9-10}
\textbf{Model} & \textbf{Scheduler} & \textbf{Experts} & \textbf{Latency} & \textbf{Experts} & \textbf{Latency} & \textbf{Experts} & \textbf{Latency} & \textbf{Experts} & \textbf{Latency} \\
\midrule
\multirow{2}{*}{Baseline} 
& FCFS & 203.98 & 20.17 & 203.92 & 20.17 & 204.67 & 20.20 & 204.67 & 20.14 \\
& PS   & 194.59 & 19.44 & 190.81 & 19.25 & 187.76 & 19.02 & 187.65 & 19.07 \\
\midrule
Phase-MoE 
& FCFS & 187.86 & 19.01 & 191.02 & 19.19 & 192.90 & 19.33 & 192.37 & 19.28 \\
(Top-128)& PS & \underline{143.37} & \underline{15.78} & \underline{124.48} & \underline{14.59} & \underline{115.34} & \underline{13.92} & \underline{112.73} & \underline{13.74} \\
\midrule
Phase-MoE
& FCFS & 168.81 & 17.55 & 172.01 & 17.85 & 173.02 & 17.79 & 172.65 & 17.78 \\
(Top-96) & PS & \textbf{118.24} & \textbf{14.13} & \textbf{102.05} & \textbf{13.11} & \textbf{92.20} & \textbf{12.52} & \textbf{89.65} & \textbf{12.38} \\
\bottomrule
\end{tabular}
}
\end{table}
Table~\ref{tab:continuous_batching_compact} separates the effects of scheduling and phase-constrained routing discussed in Section~\ref{sec:problem_formulation}. At $C=128$ and $B_{\mathrm{step}}=8$, PS groups requests at nearly the same denoising phase (Appendix~\ref{app:full_batching_results}), yet the unconstrained baseline still uses most of the experts in a layer. With \textit{Top-96 + FCFS}, each phase has a restricted pool, but requests at different phases can be served together. The batch therefore uses more experts on average than any one pool contains. 

Phase-MoE encourages neighbouring phases to share experts (Figure~\ref{fig:bias_evolution}). Grouping requests at these phases allows the batch to reuse expert weights. Compared with \textit{Baseline + FCFS}, our recommended \textit{Top-128 + PS} uses $44.9\%$ fewer distinct experts per layer on average and reduces mean A100 MoE kernel latency by $31.8\%$. Both reductions are larger with \textit{Top-96 + PS}.


\begin{table}[htbp]
\centering
\small
\caption{\textbf{End-to-End Continuous Batching Serving on NVIDIA H100}. We serve the same $900$ multi-domain requests with $C=128$, $B_{\mathrm{step}}=8$ and $B=32$. Throughput ($\mathrm{TPS}_{\mathrm{wall}}$) is the total number of output tokens divided by elapsed wall-clock time. Percentages give the change from FCFS to PS for each checkpoint. The checkpoints generate different numbers of output tokens, so we compare request latencies within each checkpoint (Appendix~\ref{subsec:app_starvation_tail_latency}).}
\label{tab:e2e_h100_telemetry}
\resizebox{\textwidth}{!}{
\begin{tabular}{llcccccc}
\toprule
\textbf{Model} & \textbf{Scheduler} & \textbf{Experts ($U$)} & \textbf{MoE Lat. (ms)} & \textbf{Throughput ($\mathrm{TPS}_{\mathrm{wall}}$)} & \textbf{Mean Req Lat. (s)} & \textbf{P95 / P99 Lat. (s)} & \textbf{Sched. (ms)} \\
\midrule
\multirow{2}{*}{Baseline} 
& FCFS & 204.23 & 13.37 & 169.48 & 30.63 & 37.67 / 45.01 & 0.029 \\
& PS   & 187.35 & 12.64 (-5.5\%) & 172.42 (+1.7\%) & 28.91 (-5.6\%) & 37.94 / 47.33 (+5.2\%) & 0.052 \\
\midrule
Phase-MoE 
& FCFS & 196.08 & 12.99 & 161.26 & 38.54 & 49.28 / 54.97 & 0.030 \\
(Top-128) & PS & \underline{115.12} & \underline{10.09} (-22.3\%) & \underline{181.85} (+12.8\%) & \underline{36.85} (-4.4\%) & 52.87 / 61.15 (+11.2\%) & 0.051 \\
\midrule
Phase-MoE 
& FCFS & 177.01 & 12.32 & 161.99 & 38.23 & 48.09 / 54.67 & 0.032 \\
(Top-96)  & PS & \textbf{91.52} & \textbf{9.36} (-24.0\%) & \textbf{183.53} (+13.3\%) & \textbf{35.62} (-6.8\%) & 54.43 / 65.67 (+20.1\%) & 0.054 \\
\bottomrule
\end{tabular}
}
\end{table}

\textbf{End-to-end serving throughput and latency.} On the H100, switching from FCFS to PS reduces MoE kernel latency and increases end-to-end throughput by about $13\%$ for both \textit{Top-128} and \textit{Top-96} (Table~\ref{tab:e2e_h100_telemetry}). For both checkpoints, mean request latency falls, although the 99th percentile increases (Appendix~\ref{subsec:app_starvation_tail_latency}). With PS, both variants also generate more tokens per second than the unconstrained \textit{Baseline + FCFS}.
\section{Conclusion}
\label{sec:conclusion}
Mixture-of-experts (MoE) layers let us scale block diffusion language models while activating few experts per token. Under continuous batching, requests with different prompts or at different denoising phases can together require nearly all expert weights in a layer. Phase-MoE uses the denoising phase to guide routing and scheduling. Through a soft-to-hard curriculum, Phase-Constrained MoE learns a fixed candidate pool for each layer and phase, leaving routing unrestricted during prefill and block commitment. At inference, the Phase Scheduler groups requests at neighbouring phases to exploit the overlap between their pools. In our serving experiments, this combination reduced MoE kernel latency and increased end-to-end throughput. Smaller expert pools yielded greater savings at a higher cost in generation quality. While we used a uniform pool size across phases, a natural next question is whether allocating different pool sizes across phases could improve this trade-off.

\subsection*{AI use statement}
In this work, we used generative AI tools for polishing the manuscript's writing and for assistance with code generation. We have reviewed all AI-assisted work, performing rigorous manual checks on all LLM-generated code and verifying the accuracy of all refined text. We take full responsibility for the content of this work, including text, claims, and artifacts produced with the aid of generative AI.

\subsection*{Reproducibility statement}
We have taken the following steps to ensure the reproducibility of this work:
\begin{itemize}[leftmargin=*, noitemsep, topsep=2pt]
    \item \textbf{Code:} The complete source code for training (Phase-Constrained MoE) and inference (Phase Scheduler) is publicly available at \url{https://github.com/VanHoann/dllm_project}.
    \item \textbf{Theory and Proofs:} The formal derivation bounding the batch-level expert union and the mathematical justification for the Soft Shaping dynamics are fully detailed in Appendix \ref{app:routing_dynamic}.
    \item \textbf{Algorithms:} The continuous batching dispatch logic is explicitly formulated in Algorithm \ref{alg:phase_aware_scheduler}.
    \item \textbf{Experimental Setup:} Appendix \ref{app:experimental_setup_full} details the hardware infrastructure, datasets, and complete hyperparameter grids (Table \ref{tab:hyperparameters_full}).
    \item \textbf{Ablations:} To ensure our findings isolate the architectural impact, comprehensive baselines and ablations isolating the routing constraints are provided in Appendix \ref{sec:ablation_studies}.
\end{itemize}

\bibliography{iclr2027_conference}
\bibliographystyle{iclr2027_conference}

\clearpage

\section*{Table of Notation}

\begin{table}[h!]
\renewcommand*{\arraystretch}{1.2}
\begin{tabularx}{\textwidth}{p{0.28\textwidth}X}
\toprule
\textbf{Symbol} & \textbf{Description} \\
\midrule
\multicolumn{2}{l}{\textbf{Architecture \& Diffusion Dynamics}} \\
\midrule
$B$ & Parallel block size (number of tokens predicted simultaneously) \\
$\phi \in \{0, 1, \dots, B\}$ & Temporal denoising phase (remaining masked token count) of a block; mask density is $\phi/B$ \\
$\Delta\phi$ & Intra-batch phase spread ($\max_{m \in \mathcal{E}} \phi_m - \min_{m \in \mathcal{E}} \phi_m$) \\
$N$ & Total number of routed experts in the MoE layer \\
$k$ & Top-$k$ expert routing capacity per token \\
$K_{\mathrm{hard}}$ & Maximum candidate expert pool size active per phase after hard pruning ($K_{\mathrm{hard}} \ll N$) \\
\midrule
\multicolumn{2}{l}{\textbf{MoE Routing \& Optimization}} \\
\midrule
$M \in \mathbb{R}^{(B+1) \times N}$ & 2D phase-bias matrix conditioning routing on the temporal phase \\
$M_{0,:}, M_{>0,:}$ & Phase~0 bias row ($\phi=0$, prefill/commit) and active-denoising bias submatrix ($\phi>0$) \\
$\widetilde{M}_{>0,:}$ & Smoothed active-phase bias submatrix after 1D Gaussian convolution (before double mean-centering) \\
$s_{j,i}$ & Unbiased gating score for expert $j$ on token $i$ \\
$\mathcal{S}_i$ (or $\mathcal{S}_{m,i}$) & Set of $k$ routed experts for token $i$ (in sequence $m$) \\
$\mathcal{C}_\phi$ & Strict candidate expert support set for phase $\phi$ ($|\mathcal{C}_\phi| = K_{\mathrm{hard}}$) \\
$J(A, B)$ & Jaccard similarity index between sets $A$ and $B$, defined as $\frac{|A \cap B|}{|A \cup B|}$ \\
$L_{\phi, j}$ & Aggregated token load for expert $j$ at phase $\phi$ over a micro-batch \\
$\lambda_{\mathrm{lb}}, \lambda_{\mathrm{spec}}$ & Coefficients for load-balancing push and phase-specialization pull \\
$\mathcal{G}_\sigma$ & 1D Gaussian smoothing kernel with bandwidth $\sigma$ \\
\midrule
\multicolumn{2}{l}{\textbf{Systems \& Continuous Batching}} \\
\midrule
$B_{\mathrm{step}}$ & Step batch size (number of concurrent sequences dispatched per forward pass) \\
$C$ & Active request concurrency in the serving engine \\
$U$ & Mean unique expert weights fetched from HBM to SRAM per forward step \\
$T_{\text{MoE}}$ & MoE layer inference execution latency \\
$c_{\mathrm{mem}}, c_{\text{comp}}$ & Cost coefficients for HBM expert weight transfer and token arithmetic compute \\
$\mathcal{P}$ & Global pool of active requests \\
$\mathcal{Q}_{\text{comp}}, \mathcal{Q}_{\text{dec}}$ & Execution queues for compute-bound ($\phi=0$) and memory-bound ($\phi>0$) requests \\
$\mathcal{E}$ & Scheduled contiguous execution batch minimizing phase spread \\
$t_{m, \mathrm{wait}}$ & Accumulated queue wait time (in steps) for sequence $m$ \\
$\tau$ & Dynamic starvation threshold triggering priority scheduling for delayed requests \\
\bottomrule
\end{tabularx}
\end{table}

\vfill
\clearpage

\begin{center}
{\bf \Large Table of Contents \& Appendix}
\end{center}
\vspace{1.5em}

\tableofcontents
\vfill

\clearpage

\appendix

\section{Background and Extended Related Work}
\label{app:background}

There are two costs to account for when generating a sequence of tokens. One is the number of evaluations of the language model. The other is the amount of data read from memory in each evaluation. We first consider these costs for autoregressive generation, then introduce discrete diffusion as a way to update several positions in parallel. Block diffusion language models (BDLMs) use both constructions. One still samples from left to right, except that the conditionals are now distributions on blocks. A discrete diffusion process samples each block using bidirectional attention within it. If a network contains a mixture-of-experts (MoE) layer, the router selects a few experts for each token. Different tokens in the same block can select different experts. A single denoising step may therefore require the weights of nearly every expert in the layer, even though each position uses only a few. It is this \emph{Expert Explosion} that we wish to account for in the cost model below.

\subsection{Autoregressive Language Modeling}
\label{sec:bg_autoregressive}
Let $x=(x_1,\ldots,x_L)$ be a sequence of $L$ tokens drawn from a finite vocabulary $\mathcal V$. Denote by $x_{<i}$ the prefix $(x_1,\ldots,x_{i-1})$. To specify an autoregressive (AR) language model it suffices to give a distribution for the next token, for each possible prefix. Indeed, the likelihood of an observed sequence $x$ is given by the chain rule,
\begin{equation}
p_\theta(x)=\prod_{i=1}^{L}p_\theta(x_i\mid x_{<i}).
\end{equation}
In the models of interest here a single Transformer, with a causal attention mask, gives these conditional probabilities~\citep{vaswani2017attention}. We estimate its parameters $\theta$ by maximum likelihood. For one training sequence the log-likelihood is $\log p_\theta(x)=\sum_i\log p_\theta(x_i\mid x_{<i})$, which gives the expected negative log-likelihood under the data distribution
\begin{equation}
\mathcal L_{\mathrm{AR}}(\theta)=-\mathbb E_{x\sim p_{\mathrm{data}}}
\left[\sum_{i=1}^L\log p_\theta(x_i\mid x_{<i})\right].
\end{equation}
At training time $x$ is given, so that all terms in this sum can be computed in parallel. For sampling, the prefix $x_{<i}$ is itself the outcome of $i-1$ draws. To generate a sequence of length $L$ in this way requires $L$ successive forward passes.
It would be wasteful at step $i$ to pass all $i$ positions through the network again. For instance, in one attention head the first $i-1$ rows of the triangular array of scores would be exactly the ones computed earlier. In practice one keeps the corresponding keys and values in a key--value (KV) cache~\citep{kwon2023efficient}. With this cache only the last row needs to be computed, at a cost linear in $i$ rather than quadratic for full attention on the prefix. 

The cache is itself of size proportional to $i$, and the decoder reads it at each step. There are also the model weights to read from high-bandwidth memory (HBM), for just one new token per sequence. At small batch sizes most of the time can be spent on these two reads~\citep{DBLP:conf/mlsys/PopeDCDBHXAD23}. Processing several tokens together allows them to share the cost of reading any weights they have in common.

\subsection{Discrete Denoising Diffusion Processes}
\label{sec:bg_discrete_diffusion}

To overcome the sequential bottleneck of AR modeling, diffusion models recast generation as a parallel, iterative denoising process. While originally developed for continuous Euclidean spaces~\citep{ho2020denoising}, the framework has been extended to categorical spaces, providing a principled method for modeling text and other discrete structures~\citep{austin2021structured}. A general introduction to diffusion models is provided in \citet{pauline2025foundations}.

\subsubsection{Forward Corruption Process}
Let $x^{(0)}\in\mathcal V^L$ be a clean sequence. The forward process is a Markov chain $x^{(0)},\ldots,x^{(T)}$. At step $t$, each token is corrupted independently given the preceding sequence,
\begin{equation}
q(x^{(t)}\mid x^{(t-1)})
= \prod_{i=1}^{L}
\mathrm{Cat}\!\left(x_i^{(t)}\mid Q_t\mathbf e_{x_i^{(t-1)}}\right),
\end{equation}
where $\mathbf e_v$ is the one-hot column vector for token $v$. The $v$th column of the transition matrix $Q_t$ gives the distribution of the next state of a token currently in state $v$.
We consider the absorbing-state process used in masked diffusion language models~\citep{austin2021structured,sahoo2024simple}. We extend the vocabulary to $\mathcal V^+=\mathcal V\cup\{\texttt{[MASK]}\}$ and write $\mathbf m=\mathbf e_{\texttt{[MASK]}}$. At step $t$, an unmasked token retains its value with probability $\alpha_{t\mid t-1}\in[0,1]$ and is masked otherwise. Once masked, it remains as such throughout the forward process. The transition matrix on $\mathcal V^+$ is therefore
\begin{equation}
Q_t = \alpha_{t\mid t-1} I
+ (1-\alpha_{t\mid t-1})\,\mathbf m\mathbf 1^\top,
\end{equation}
where $\mathbf 1$ is the vector of ones.
A token retains its original value at time $t$ if it survives every masking step. This occurs with probability $\bar\alpha_t=\prod_{s=1}^{t}\alpha_{s\mid s-1}$, giving the conditional distribution
\begin{equation}
q(x^{(t)}\mid x^{(0)})
= \prod_{i=1}^{L}
\mathrm{Cat}\!\left(x_i^{(t)}\mid
\bar\alpha_t\mathbf e_{x_i^{(0)}}+(1-\bar\alpha_t)\mathbf m\right).
\end{equation}
Choosing $\bar\alpha_T=0$ makes the terminal sequence fully masked. 

\subsubsection{Reverse Denoising Process and Objective}

Suppose we are given the noisy sequence $x^{(t)}$. To sample the preceding sequence $x^{(t-1)}$ under the forward process, we would need its marginal distribution $q(x^{(t-1)})$. Indeed, by Bayes' rule,
\[
q(x^{(t-1)}\mid x^{(t)})
\propto q(x^{(t)}\mid x^{(t-1)})\,q(x^{(t-1)}).
\]
Computing this marginal requires averaging over clean sequences drawn from $p_{\mathrm{data}}$. We therefore approximate the reverse transition by a model with parameters $\theta$. Starting from $x^{(T)}\sim p_{\mathrm{noise}}$, we draw the tokens at step $t-1$ independently given the entire sequence at step $t$. The joint distribution of the resulting trajectory is
\begin{equation}
    p_\theta(x^{(0:T)})=p_{\mathrm{noise}}(x^{(T)})
    \prod_{t=1}^T\prod_{i=1}^L
    p_\theta(x_i^{(t-1)}\mid x^{(t)},t).
\end{equation}

For a training sequence we also know $x^{(0)}$, so we can compute the posterior $q(x^{(t-1)}\mid x^{(t)},x^{(0)})$ from the forward process. Maximizing the evidence lower bound (ELBO) on the sequence log-likelihood $\log p_\theta(x^{(0)})$ fits the reverse transitions to these posteriors. For $t>1$ the fit is measured by the KL divergence from the posterior to the learned transition. At $t=1$ the target is the observed sequence itself.

Consider now independent absorbing masks, and let $\bar\alpha_t$ be the probability that a token is still visible at step $t$, with $\bar\alpha_0=1$ and $\bar\alpha_T=0$. A visible token is simply copied in the reverse step. Given a mask, the probability of revealing the token in this step is $\omega(t)=(\bar\alpha_{t-1}-\bar\alpha_t)/(1-\bar\alpha_t)$. The network supplies the distribution of its clean value. Under this parameterization the part of the negative ELBO that depends on $\theta$ is a weighted cross-entropy~\citep{shi2024simplified},
\begin{equation}
    \mathcal L_{\mathrm{MDLM}}(\theta)=-T\,\mathbb E\!\left[
    \omega(t)\sum_{i:\,x_i^{(t)}=\texttt{[MASK]}}
    \log p_\theta(x_i^{(0)}\mid x^{(t)},t)\right].
\end{equation}

Here $x^{(0)}\sim p_{\mathrm{data}}$, $t$ is uniform on $\{1,\ldots,T\}$, and $x^{(t)}\sim q(\cdot\mid x^{(0)})$. Each prediction can use visible tokens on either side of the mask. Since all predictions at step $t$ condition on the same $x^{(t)}$, the denoiser can compute them in a single forward pass. The clean values of two masked tokens may remain dependent given $x^{(t)}$, even though the factorized reverse transition samples them independently when both are revealed in the same step~\citep{liu2025discretecopula}.

\subsection{Block Diffusion Language Models (BDLMs)}
\label{sec:bg_bdlms}

The autoregressive factorization also applies if we group consecutive tokens into blocks. Let $B$ be the block size and write $\mathbf{x}_b=(x_{(b-1)B+1},\ldots,x_{\min(bB,L)})$ for block $b$ of a sequence $x$ of length $L$. The last block may contain fewer than $B$ tokens. Write $\mathbf{x}_{<b}$ for the preceding blocks. The log-likelihood of $x$ is then
\begin{equation}
    \log p_\theta(x)=\sum_{b=1}^{\lceil L/B\rceil}
    \log p_\theta(\mathbf{x}_b\mid\mathbf{x}_{<b}).
\end{equation}
A block diffusion language model (BDLM) uses discrete diffusion to sample from each of these block conditionals~\citep{arriola2025block,fathi2025unifying}.

Consider the conditional for block $b$. Its prefix $\mathbf{x}_{<b}$ has already been sampled and stays fixed while $\mathbf{x}_b^{(t)}$ changes from one denoising step to the next. Within $\mathbf{x}_b^{(t)}$ a token can attend to tokens on its left and on its right. Thus one evaluation of the denoiser gives predictions for all masked tokens in the block, although sampling the block generally takes several such evaluations.

Only the current block needs to be processed again at each step. Indeed, the block-causal attention mask prevents tokens in $\mathbf{x}_{<b}$ from attending to block $b$, so their keys and values are the same at every step. We retain them in a key--value (KV) cache, as in autoregressive decoding. When $\mathbf{x}_b$ is fully denoised, its clean tokens in turn supply the keys and values to cache for subsequent blocks.

\subsubsection{Temporal Denoising Phase and Mask Density}
\label{subsec:bg_mask_density}

Consider the successive inputs to the denoiser while sampling block $b$. We call the number $\phi$ of tokens still masked in $\mathbf{x}_b^{(t)}$ the \emph{temporal denoising phase}. If the block has length $B_b=|\mathbf{x}_b|$, then $\phi\in\{0,\ldots,B_b\}$ and its mask density is $\phi/B_b$. A token once revealed stays visible. Thus, if the sampler reveals $r$ tokens together, the phase changes from $\phi$ to $\phi-r$. The sampler need not visit every phase.

\begin{enumerate}
    \item \textbf{Active denoising ($\phi>0$).} Suppose only one mask remains. We still evaluate the whole block, since revealing a token can change the attention output at any other token in that block. The prefix $\mathbf{x}_{<b}$ supplies the same cached keys and values on every pass. For an MoE layer, much of the cost can come from loading an expert for just a few tokens. There is then little arithmetic per byte of expert weights read, and the layer can be \emph{memory-bound}.
    \item \textbf{Context commitment ($\phi=0$).} We now have the clean block $\mathbf{x}_b$. A single pass over its tokens gives the keys and values to append to the cache before moving on to block $b+1$~\citep{arriola2025block}. Each matrix multiplication can reuse a weight across the tokens to which it applies. Given sufficient reuse, the multiplication can be \emph{compute-bound}. For expert weights, this depends on how many tokens in the batch are assigned to that expert.
\end{enumerate}

When few tokens in a block are visible, there is little within-block evidence for its content. As more tokens are revealed, they can constrain even the grammatical form of a missing token. This motivates using $\phi$ to determine which experts the router can select in \emph{Phase-Constrained MoE} (Section~\ref{sec:phase_constrained_moe}).

\subsection{Mixture-of-Experts (MoE) and Arithmetic Constraints}
\label{sec:bg_moe}

A sparse mixture-of-experts (MoE) layer increases model capacity without a proportional increase in computation per token~\citep{shazeer2017outrageously,fedus2022switch}. It replaces the feed-forward network of a Transformer layer with $N$ experts of the same architecture, each with its own weights. For each token, a learned router scores all $N$ experts and selects only $k\ll N$ of them to process its hidden state.

\subsubsection{Standard Top-\texorpdfstring{$k$}{k} Routing}

Let $h_i\in\mathbb R^d$ be the hidden state entering the layer at token $i$. To each expert $j$ the router assigns a score $s_{j,i}$, given by entry $j$ of $\operatorname{softmax}(W_g h_i)$ for a learned matrix $W_g\in\mathbb R^{N\times d}$. We want to retain $k$ of these scores, where usually $k\ll N$. The choice that retains the most probability mass is precisely the set of top-$k$ experts,
\begin{equation}
    \mathcal S_i
    = \argTopK_{j\in\{1,\ldots,N\}}\left(s_{j,i},\,k\right).
\end{equation}
The sum of the retained scores can be less than one. In the formulation used here we divide by this sum, so that a token with representation $h_i$ leaves the MoE layer with representation
\begin{equation}
    \operatorname{MoE}(h_i)
    = \frac{\sum_{j\in\mathcal S_i}s_{j,i}\,E_j(h_i)}
           {\sum_{j\in\mathcal S_i}s_{j,i}},
\end{equation}
where $E_j(h_i)$ is the output of expert $j$ on that token. For a block of $B$ tokens there are $Bk$ terms to evaluate in the numerators. A given expert may of course occur in several of them. It is the size of the union $\bigcup_{i=1}^{B}\mathcal S_i$ that counts the distinct expert weight sets needed for the block.

\subsubsection{The Hardware Cost Model and the Expert Explosion}

The preceding count gives a convenient estimate of the cost of a forward pass. Let $n_j$ be the number of tokens sent to expert $j$ in a block of length $B$. We have $\sum_{j=1}^N n_j=Bk$, whatever choices the router makes. Of interest for memory traffic is how many of the $n_j$ are nonzero. Indeed, once the weights of expert $j$ have been read from high-bandwidth memory (HBM), they can be used for all $n_j$ tokens. In the model of \citet{oncescu2025opportunistic} the cost for this expert is zero for $n_j=0$ and $c_{\mathrm{mem}}+n_j c_{\mathrm{comp}}$ otherwise. Here $c_{\mathrm{mem}}$ is the time to read one expert's weights into on-chip memory, and $c_{\mathrm{comp}}$ the marginal time for one token evaluated by that expert. Summing these costs gives the approximation used for block diffusion by \citet{chen2026dynamic},
\begin{equation}
    \label{eq:moe_cost}
    T_{\mathrm{MoE}} \approx
    c_{\mathrm{mem}}\left|\bigcup_{i=1}^{B}\mathcal S_i\right|
    +c_{\mathrm{comp}}Bk.
\end{equation}

Take first a single sequence decoded autoregressively. Here $B=1$ and the union has just $k$ elements. The same is possible for a diffusion block of any length if all its tokens use the same experts. At the opposite extreme, $Bk$ assignments may cover as many as $\min(Bk,N)$ experts. The arithmetic for a given $B$ and $k$ is fixed in either case. It is the first term in Equation~\ref{eq:moe_cost} that grows as the selections diverge. We refer to this growth as \emph{Expert Explosion}~\citep{chen2026dynamic}. If the union covers most of the layer, one pays for reading nearly all its expert weights on that pass. This can leave decoding memory-bound even with many tokens processed in parallel.

There is a second union to consider under continuous batching~\citep{yu2022orca,kwon2023efficient}. A single iteration can include blocks from several requests at quite different denoising phases. Even a small set of experts per block can give a large set for the batch if the blocks have few experts in common. This is the difficulty with applying a routing restriction to each block in isolation at inference. Section~\ref{sec:problem_formulation} takes up this case and motivates the phase-dependent constraint we impose on routing during training.

\section{Mathematical Justification for Phase-MoE Dynamics}
\label{app:routing_dynamic}

During Soft Shaping (Section~\ref{subsec:two_stage_optimization}), the bias of an expert is allowed to vary with the number of masks left in the block. The Gaussian smoothing step specifies how a bias learned at one such phase enters the update at another.

\subsection{Gaussian Smoothing of the Accumulated Bias}

Let us fix an iteration $t$ and restrict attention to the active phases $\phi>0$. Denote the corresponding rows of the bias matrix by $M^{(t)}_{>0,:}$ and their increment by $\Delta M^{(t)}_{>0,:}$. Before double mean-centering, the new bias is
\begin{equation}
    \widetilde M^{(t+1)}_{>0,:}=(M^{(t)}_{>0,:}+\Delta M^{(t)}_{>0,:})\ast\mathcal G_\sigma,
\end{equation}
where we convolve each expert column with the same normalised Gaussian kernel. In particular, even on an iteration for which $\Delta M^{(t)}_{>0,:}=0$, a peak in an expert's bias at one phase is averaged with its values at neighbouring phases. With the alternative rule $M^{(t)}_{>0,:}+\Delta M^{(t)}_{>0,:}\ast\mathcal G_\sigma$, this peak would simply carry over. Indeed, if the same increment were made at every iteration, its contribution after smoothing and centering would be added indefinitely to the bias.

Write $K$ for convolution followed by double mean-centering. The latter removes, in particular, any constant added to the bias of one expert at all phases. We have $M^{(t+1)}_{>0,:}=K M^{(t)}_{>0,:}+K \Delta M^{(t)}_{>0,:}$. An increment $\Delta M^{(t)}_{>0,:}$ therefore contributes $K \Delta M^{(t)}_{>0,:}$ when it is made, $K^2 \Delta M^{(t)}_{>0,:}$ one iteration later, and so on. Assuming $M^{(0)}_{>0,:}=0$, unrolling this recursion gives $M^{(T)}_{>0,:}=\sum_{s=0}^{T-1} K^{T-s}\Delta M^{(s)}_{>0,:}$. Because $K\Delta M^{(s)}_{>0,:}$ is doubly centered, if $K$ contracts doubly centered matrices by a factor $\rho\in[0,1)$ in Frobenius norm, then
\begin{equation}
    \|M^{(T)}_{>0,:}\|_F
    \leq \sum_{s=0}^{T-1} \|K^{T-s}\Delta M^{(s)}_{>0,:}\|_F
    \leq (1+\rho+\rho^2+\cdots)\sup_{t\geq 0}\|K \Delta M^{(t)}_{>0,:}\|_F
    = \frac{\sup_{t\geq 0}\|K \Delta M^{(t)}_{>0,:}\|_F}{1-\rho}.
\end{equation}
Under this condition on the filter at the active phases, including the endpoints, bounded increments give a uniformly bounded bias.

For routing, smoothing gives nearby phases similar preferences through the bias term. Two tokens at phases $\phi$ and $\phi+1$ can still select disjoint sets of experts, since their hidden states also enter the top-$k$ decision. When their selections do overlap, the Phase Scheduler can batch the two blocks and reuse the weights of each expert they have in common.

\subsection{Masked Double Mean-Centering and Routing Domination}

Of the biases learned during denoising, some can be removed without any change in expert selection. Indeed, adding a constant to all $N$ biases at phase $\phi$ has no effect on a comparison between two experts at that phase. A constant added to the bias of just one expert is another matter. Let us write $s_{j,i}\in[0,1]$ for the router score of expert $j$ on token $i$, after the softmax or sigmoid activation. What enters the top-$k$ ranking is the sum $s_{j,i}+M_{\phi,j}$. If we consider experts $j$ and $\ell$ with
\begin{equation}
    |M_{\phi,j}-M_{\phi,\ell}|>|s_{j,i}-s_{\ell,i}|,
\end{equation}
the sign of the difference between their two sums is the sign of $M_{\phi,j}-M_{\phi,\ell}$. It follows that even a token with a higher score for $\ell$ can be sent to $j$ in its place. Tokens sent to the same experts may of course assign them different mixture weights.

We use the bias to express a preference at a particular phase. For instance, if adding an offset to one expert's column suffices to account for its advantage throughout denoising, we would like to discard that offset. To this end, let $\widetilde M_{>0,:}\in\mathbb R^{B\times N}$ denote the matrix obtained by Gaussian smoothing. Write
\begin{align}
    \mu_{\mathrm{row},\phi} &= \frac{1}{N}\sum_{j=1}^N\widetilde M_{\phi,j}, \\
    \mu_{\mathrm{col},j} &= \frac{1}{B}\sum_{\phi=1}^B\widetilde M_{\phi,j}, \\
    \mu_{\mathrm{global}} &= \frac{1}{BN}\sum_{\phi=1}^B\sum_{j=1}^N\widetilde M_{\phi,j}.
\end{align}
The restriction to $\phi>0$ is important here. An expert's column mean is its mean during denoising, so the commitment row ($\phi=0$) takes no part in the calculation. The double-centered bias at an active phase is
\begin{equation}
    M_{\phi,j}=\widetilde M_{\phi,j}
    -\mu_{\mathrm{row},\phi}-\mu_{\mathrm{col},j}+\mu_{\mathrm{global}}.
\end{equation}
By summing this expression we get $\sum_{j=1}^N M_{\phi,j}=0$ for each active phase and $\sum_{\phi=1}^B M_{\phi,j}=0$ for each expert. Returning to the two experts above, their new bias difference is just
\[
    M_{\phi,j}-M_{\phi,\ell}
    =(\widetilde M_{\phi,j}-\widetilde M_{\phi,\ell})
     -(\mu_{\mathrm{col},j}-\mu_{\mathrm{col},\ell}).
\]
Thus any advantage of $j$ over $\ell$ that was common to all denoising phases has disappeared from the comparison. The part specific to phase $\phi$ can still decide which of the two is selected.

\subsection{Formal Derivation of the Batch-Level Expert Bound}
\label{app:formal_bound_derivation}

Recall that hard pruning assigns to each denoising phase $\phi$ a pool $\mathcal C_\phi$ from which the router selects its experts (Section~\ref{subsec:two_stage_optimization}). We work at a single layer, so that $\mathcal C_\phi$ is the same set for every block at phase $\phi$. Of interest here is the number of these experts for which weights are needed in one pass of the layer.

\begin{proposition}
Let $\mathcal E$ be a batch of $B_{\mathrm{step}}$ sequences, and suppose that $|\mathcal C_\phi|=K_{\mathrm{hard}}$ for $1\leq\phi\leq B$. If each sequence in $\mathcal E$ is at the same denoising phase, at most $K_{\mathrm{hard}}$ distinct experts are used, whatever the size of $\mathcal E$.
\end{proposition}

\begin{proof}
Denote the phase of sequence $m$ by $\phi_m$ and the $k$ experts chosen for its $i$-th block token by $\mathcal S_{m,i}$. For a single sequence the set of experts to be read is contained in $\mathcal C_{\phi_m}$, since each $\mathcal S_{m,i}$ is a subset of this pool. For the batch the corresponding count is therefore
\begin{equation}
    U = \left|\bigcup_{m\in\mathcal E}\bigcup_{i=1}^{B}\mathcal S_{m,i}\right|
      \leq \left|\bigcup_{m\in\mathcal E}\mathcal C_{\phi_m}\right|.
\end{equation}
The inequality allows different phases in the same batch. Under the hypothesis of the proposition, however, there is some $\bar\phi$ such that $\phi_m=\bar\phi$ for all $m\in\mathcal E$. The last union then consists of the members of $\mathcal C_{\bar\phi}$ alone, giving $U\leq K_{\mathrm{hard}}$.
\end{proof}

For the Phase Scheduler (Algorithm~\ref{alg:phase_aware_scheduler}), this hypothesis amounts to taking the phase spread $\Delta\phi=\max_{m\in\mathcal E}\phi_m-\min_{m\in\mathcal E}\phi_m$ equal to zero. There may be more expert evaluations as $B_{\mathrm{step}}$ increases. But as long as the phase is common to the batch, the cost of reading expert weights from high-bandwidth memory in Equation~\ref{eq:moe_cost} is bounded by $c_{\mathrm{mem}}K_{\mathrm{hard}}$.

\noindent\textbf{Extension to mixed-phase batching ($\Delta\phi>0$).}
It remains to consider a batch whose sequences are at different denoising phases. Let $\phi_{\min}$ be the smallest phase in $\mathcal E$, so the largest is $\phi_{\min}+\Delta\phi$. Every expert selected in the batch belongs to at least one of the pools $\mathcal C_{\phi_{\min}},\ldots,\mathcal C_{\phi_{\min}+\Delta\phi}$. We may include a pool in this list even if no sequence in $\mathcal E$ is at that phase.

Consider first two successive pools. Both have size $K_{\mathrm{hard}}$, and their Jaccard similarity is
\[
    J_\phi
    = \frac{|\mathcal C_\phi\cap\mathcal C_{\phi+1}|}
           {|\mathcal C_\phi\cup\mathcal C_{\phi+1}|}.
\]
The intersection and the union together count the members of each pool once, giving $2K_{\mathrm{hard}}$ in total. Solving for the size of the intersection gives
\[
    |\mathcal C_{\phi+1}\setminus\mathcal C_\phi|
    = K_{\mathrm{hard}}-|\mathcal C_\phi\cap\mathcal C_{\phi+1}|
    = K_{\mathrm{hard}}\frac{1-J_\phi}{1+J_\phi}.
\]
Now take the pools in order, starting with the $K_{\mathrm{hard}}$ experts in $\mathcal C_{\phi_{\min}}$. At the next phase we add precisely those experts absent from the first pool. At each subsequent phase $\phi+1$ we add at most $|\mathcal C_{\phi+1}\setminus\mathcal C_\phi|$, since some of the experts absent at $\phi$ may have occurred earlier. We thus obtain
\begin{equation}
    U\leq \left|\bigcup_{\phi=\phi_{\min}}^{\phi_{\min}+\Delta\phi}\mathcal C_\phi\right|
    \leq \min\!\left\{N,\,
        K_{\mathrm{hard}}\left(1+\sum_{\phi=\phi_{\min}}^{\phi_{\min}+\Delta\phi-1}
                     \frac{1-J_\phi}{1+J_\phi}\right)\right\}.
\end{equation}

The similarities in this bound are properties of the pools after pruning. Gaussian smoothing in Stage~1 encourages the biases of an expert to vary smoothly from one phase to the next, as illustrated by the diagonal bands in Figure~\ref{fig:bias_evolution}. To obtain $J_\phi$ itself, one needs the identities of the $K_{\mathrm{hard}}$ experts retained at each of the two phases.

At $C=128$ and $B_{\mathrm{step}}=8$, the phase spread averages $1.04$ for Top-128 and $1.03$ for Top-96 (Table~\ref{tab:appendix_continuous_batching_full}). A batch uses $112.73$ distinct experts on average for Top-128 and $89.65$ for Top-96, both fewer than the number available at one phase. In the $C=64$ and $B_{\mathrm{step}}=16$ competitor sweep (Table~\ref{tab:competitor_hardware}), the mean spreads are $5.66$ and $5.59$, and the counts rise to $141.70$ and $104.52$, respectively. Removing Gaussian smoothing reduces overlap between neighbouring pools. For Top-128 in the first setting, it raises the mean number of distinct experts from $112.73$ to $148.32$, a $31.6\%$ increase (Table~\ref{tab:ablation_master}).

\section{Experimental Setup, Hardware, and A/B Testing Methodology}
\label{app:experimental_setup_full}

This section details the infrastructure, dataset configurations, and hyperparameters utilized to evaluate the Phase-Constrained MoE architecture. To ensure a rigorous evaluation of our proposed routing constraints, we implemented a strict A/B testing methodology designed to isolate structural routing effects from data-driven confounding variables.

\subsection{A/B Comparison and the Performance Gap}
\label{app:ablation_justification}

For a given training budget, we would like to know how much we gain in expert reuse, and how much accuracy we give up, by restricting the experts available to a token. We therefore compare both variants of Phase-MoE with a Baseline whose router can choose among all the experts in a layer. In Phase-MoE the router chooses from a pool specific to the denoising phase, with 128 experts for Top-128 and 96 for Top-96.

All three runs start from \texttt{Ling-mini-2.0}~\citep{team2025every} and use the same 12B tokens. We devote the first 10B to continual pre-training on SmolLM-Corpus~\citep{benallal2024smollmcorpus} and the last 2B to supervised fine-tuning on OpenHermes~2.5~\citep{teknium2023openhermes25}. We use neither preference optimisation nor reinforcement learning, and we omit the auxiliary confidence loss.

Section~\ref{app:formal_bound_derivation} shows how the pool size bounds the cost of reading expert weights from high-bandwidth memory (HBM) for a batch at a single phase. To assess the corresponding change in accuracy, we compare each variant with the Baseline in Section~\ref{subsec:benchmark_performance}. For instance, Top-96 scores below the Baseline on both GSM8K and IFEval, which test arithmetic reasoning and instruction following, respectively.

The gap to \texttt{LLaDA2.0-mini} is already present for the unconstrained Baseline. Although \citet{Bie2025LLaDA20SU} start from the same autoregressive model, they average selected checkpoints after large-scale diffusion pre-training, use a curated mixture for instruction tuning and train by direct preference optimisation on 1.5 million preference pairs. An auxiliary confidence loss is used in their Confidence-Aware Parallel variant.

\noindent\textbf{Choice of checkpoint.}
It is tempting to take \texttt{LLaDA2.0-mini-preview} as the starting point since the conversion to diffusion has already been done. There are two difficulties. First, the preview has also been instruction-tuned, so resuming continual pre-training would change the distribution seen by the model after instruction tuning. Second, simply masking the experts in a frozen checkpoint leaves out the training of the router in Stage~1. In Table~\ref{tab:ablation_master}, skipping Soft Shaping and going directly to the hard mask takes \texttt{phase\_max\_vio} from $1.14$ to $7.68$ and reduces the GSM8K score to $0.305$. We therefore branch at \texttt{Ling-mini-2.0}, where we can still train each router in the course of conversion.

\subsection{Hardware Infrastructure}

We use the same training setup for the Baseline and the Phase-MoE variants. Both continual pre-training (CPT) and supervised fine-tuning (SFT) are carried out on a single node with eight NVIDIA H100 GPUs, using \texttt{dFactory}~\citep{dfactory2025}. We combine fully sharded data parallelism (FSDP2) with expert parallelism over groups of four GPUs ($\mathrm{EP}=4$).

For inference, a single GPU suffices for each of the experiments reported here. We use \texttt{dInfer}~\citep{ma2025dinfer} with \texttt{bfloat16} precision throughout. The measurements in Tables~\ref{tab:e2e_h100_telemetry} and~\ref{tab:expert_routing_audit} were made on an NVIDIA H100 (SXM5, 80~GB). The former gives the end-to-end performance of the server with continuous batching, the latter the cumulative token routing audit. For the remaining experiments we use an NVIDIA A100 (80~GB). These include the generation benchmarks, the profiling of individual MoE kernels and the simulations in which we vary the number of concurrent requests (Tables~\ref{tab:benchmark_results}, \ref{tab:continuous_batching_compact}, \ref{tab:single_gpu_hardware} and \ref{tab:competitor_performance}--\ref{tab:ablation_master}).

In relating the two sets of timings, recall that the cost of fetching an expert depends on the bandwidth available for reading its weights. The peak HBM bandwidth is about $2.0$~TB/s on the A100 and $3.35$~TB/s on the H100. For the same number of bytes saved, one would thus save more time on the A100 if both GPUs operated at peak bandwidth. How much this would improve end-to-end throughput on either device depends also on the cost of attention and of sampling over the full vocabulary~\citep{Taga2026DiffusionGemmaTR}. We therefore expect our measured end-to-end throughput gains on the H100 to be conservative estimates for devices where fetching expert weights accounts for a larger fraction of the decoding time.

\subsection{Hyperparameter Configurations and Gaussian Scaling}

\begin{table}[ht]
\centering
\caption{\textbf{Comprehensive Training and Routing Hyperparameters.} Configurations used across the baseline and Phase-MoE variants for Continual Pre-Training (CPT) and Supervised Fine-Tuning (SFT).}
\label{tab:hyperparameters_full}
\resizebox{0.9\textwidth}{!}{
\begin{tabular}{llc}
\toprule
\textbf{Category} & \textbf{Parameter} & \textbf{Value} \\
\midrule
\multirow{6}{*}{\textbf{Optimization}} 
& Optimizer & AdamW \\
& Peak Learning Rate & $1.0 \times 10^{-5}$ \\
& LR Schedule & Cosine with 5\% Warmup \\
& Weight Decay & $0.1$ \\
& Max Gradient Norm & $1.0$ \\
& Global Batch Size & $64$ \\
\midrule
\multirow{2}{*}{\textbf{Diffusion Dynamics}} 
& Target Block Size ($B$) & $32$ \\
& Sequence Length & $2048$ \\
\midrule
\multirow{4}{*}{\textbf{Phase-MoE Routing}} 
& Load Balancing Push ($\lambda_{\mathrm{lb}}$) & $0.001$ \\
& Phase Specialization Pull ($\lambda_{\mathrm{spec}}$) & $0.001$ \\
& Gaussian Smoothing $\sigma$ (for $B=32$) & $1.5$ \\
& Gaussian Kernel Window $w$ (for $B=32$) & $5$ \\
\bottomrule
\end{tabular}
}
\end{table}

Table~\ref{tab:hyperparameters_full} outlines the core hyperparameters utilized during the CPT and SFT phases. 

\noindent\textbf{Scaling the Gaussian smoothing kernel.}
During Soft Shaping, we apply a one-dimensional Gaussian kernel to each expert's bias along the phase dimension. This encourages the pools of experts retained at adjacent phases to overlap. In practice, we find little sensitivity to the precise shape of the kernel as long as the weights follow an approximately Gaussian profile.

The choice of window depends on the block size $B$. Indeed, two consecutive phases differ by one masked token, which accounts for a fraction $1/B$ of the block. In our main experiments with $B=32$, we use $\sigma=1.5$ and a window of width $w=5$, covering two phases on either side of the current phase. Keeping the same window for $B=16$ would average the biases over twice the range of mask densities. We therefore use $\sigma=1.0$ and $w=3$ for $B=16$, and $\sigma=3.0$ and $w=9$ for $B=64$. In all three cases the window radius corresponds to a change of $1/16$ in mask density.

\section{Additional Empirical Results for Section~\ref{sec:experiments}}
\label{app:extended_experiment}

We first study the cost of decoding a single sequence on one GPU. We then examine the distribution of expert lifespans across the model and follow the emergence of phase specialisation during router training.

\subsection{Single-Sequence Hardware Efficiency}
\label{app:single_gpu_hardware}

Two tokens routed to the same expert can share the cost of reading its weights, whether they belong to the same sequence or to two different sequences. To study the former case in isolation, we decode one sequence at a time ($B_{\mathrm{step}}=1$) with a block size of $B=32$.

\begin{table}[htbp]
\centering
\small
\caption{\textbf{Single-sequence inference on an NVIDIA A100 (80~GB).}
We report the mean number of distinct experts activated per forward pass (APF) out of $N=256$ experts per layer. We average over GSM8K, HumanEval and IFEval. Latency reductions are relative to the Baseline.}
\label{tab:single_gpu_hardware}
\setlength{\tabcolsep}{4pt}
\begin{tabular*}{\linewidth}{@{\extracolsep{\fill}}lrrrr@{}}
\toprule
& \multicolumn{2}{c}{APF} & \multicolumn{2}{c}{MoE latency} \\
\cmidrule(lr){2-3}\cmidrule(l){4-5}
Model & Prefill & Decode & Time (ms) & Reduction \\
\midrule
Baseline            & 77.47 & 60.13 & 9.27 & --      \\
Phase-MoE (Top-128) & 80.26 & 45.67 & 8.50 & 8.3\%   \\
Phase-MoE (Top-96)  & 79.35 & 40.93 & 8.08 & 12.8\%  \\
\bottomrule
\end{tabular*}
\end{table}

In all three models, the router assigns each of the $32$ tokens to $k$ experts. How many distinct experts do these $32k$ assignments involve? For the Baseline we find $60.13$ on average per decoding pass, compared with $45.67$ for Top-128 and $40.93$ for Top-96 (Table~\ref{tab:single_gpu_hardware}). Under the cost model of Equation~\ref{eq:moe_cost}, we thus read the weights of about $19$ fewer experts from high-bandwidth memory (HBM) per pass with Top-96. For the memory-bound MoE kernel, latency falls by $8.3\%$ with Top-128 and by $12.8\%$ with Top-96.

During prefill, the three models use much the same number of experts, between $77.47$ and $80.26$ on average. Recall that we restrict the choice of experts only during active denoising. At $\phi=0$, the router has access to all $256$ experts for context encoding, which can be compute-bound when sufficiently many tokens share each expert.

\subsection{Expert Specialisation During Soft Shaping}
\label{app:temporal_specialization}

Two denoising steps may involve the same number of experts and yet have few experts in common. Here we study how the choice of experts varies with the number $\phi$ of masks left in the block. To this end, we follow a representative MoE layer over the first $10{,}000$ steps of Soft Shaping (Section~\ref{subsec:two_stage_optimization}).

\begin{figure}[htbp]
\centering
\includegraphics[width=\linewidth]{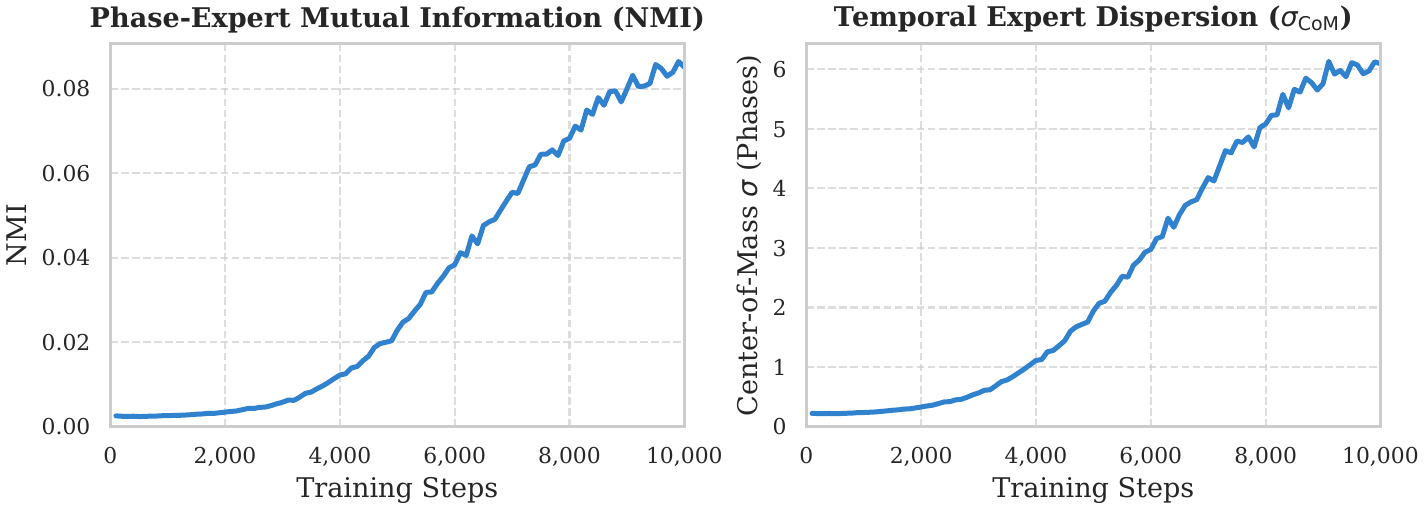}
\caption{\textbf{Evolution of expert specialisation during Soft Shaping.}
The left panel shows the normalised mutual information (NMI) between the denoising phase $\phi\in\{1,\ldots,B\}$ and the identity of the selected expert. The right panel shows the token-weighted standard deviation $\sigma_{\mathrm{CoM}}$ of the experts' centres of mass. In both panels the horizontal axis gives the training step.}
\label{fig:phase_correlation_evolution}
\end{figure}

At initialisation, the NMI is close to zero (Figure~\ref{fig:phase_correlation_evolution}, left). It increases steadily in the course of training, indicating that the distribution of tokens among experts depends increasingly on the denoising phase.

Permuting the phase labels would leave the NMI unchanged. To take the ordering of the phases into account, we compute each expert's centre of mass by averaging $\phi$ over the tokens routed to it. We then take the standard deviation of these centres, weighting each expert by the number of tokens it receives. A persistently low value of $\sigma_{\mathrm{CoM}}$ would indicate that the most frequently used experts have similar mean activation phases. As shown in Figure~\ref{fig:phase_correlation_evolution} (right), $\sigma_{\mathrm{CoM}}$ increases gradually and then levels off. Thus, even before Hard Pruning, some experts tend to be used earlier in denoising and others later.

\subsection{Expert Utilisation During Inference}
\label{app:expert_routing_audit}

The lifespan of expert $j$ in Figure~\ref{fig:expert_lifespan_distribution} is the number of phases $\phi$ for which $j\in\mathcal C_\phi$. Since all $N$ experts are eligible at $\phi=0$ and exactly $K_{\mathrm{hard}}$ at each of the $B$ denoising phases, the mean lifespan is $1+BK_{\mathrm{hard}}/N$ by construction.

An expert may belong to several pools and yet receive no tokens. To see whether this occurs in practice, we run continuous batching with requests from several domains. Each of the $19$ MoE layers has $256$ experts. For each expert we count separately the tokens it receives during prompt prefill and block commitment ($\phi=0$) and during active denoising ($\phi>0$).

\begin{table}[htbp]
\centering
\small
\caption{\textbf{Number of tokens routed to each expert during inference}
($C=128$, $B_{\mathrm{step}}=8$, $B=32$). We report cumulative counts over eligible experts. An expert is eligible for denoising if it belongs to at least one pool with $\phi>0$. We count it as active if it receives at least one token in the corresponding regime.}
\label{tab:expert_routing_audit}
\footnotesize
\setlength{\tabcolsep}{2pt}
\begin{tabular*}{\linewidth}{@{\extracolsep{\fill}}lrrrrrr@{}}
\toprule
& \multicolumn{3}{c}{Phase~0 ($\phi=0$)}
& \multicolumn{3}{c}{Denoising ($\phi>0$)} \\
\cmidrule(lr){2-4}\cmidrule(l){5-7}
& Baseline & Top-128 & Top-96 & Baseline & Top-128 & Top-96 \\
\midrule
Active / eligible & 4,864/4,864 & 4,864/4,864 & 4,864/4,864 & 4,864/4,864 & 4,864/4,864 & 4,654/4,654 \\
\midrule
Minimum         &      93 &    158 &     99 &     138 &     369 &     246 \\
5th percentile  &     824 &  1,038 &    925 &   2,598 &   5,755 &   4,256 \\
10th percentile &   1,945 &  2,128 &  2,129 &   5,965 &   9,052 &   7,814 \\
Median          &  10,276 &  8,950 &  9,615 &  29,295 &  37,863 &  40,268 \\
90th percentile &  24,259 & 20,558 & 22,177 & 102,067 & 110,288 & 120,785 \\
95th percentile &  33,284 & 27,367 & 29,531 & 145,946 & 151,438 & 166,289 \\
Maximum         & 110,007 & 88,693 & 87,951 & 731,311 & 511,233 & 552,226 \\
\midrule
Mean            &  12,485 & 10,690 & 11,514 &  46,024 &  52,728 &  57,030 \\
Std.\ dev.      &  10,922 &  8,905 &  9,589 &  53,591 &  53,437 &  60,962 \\
\bottomrule
\end{tabular*}
\end{table}

We find no dead experts in any of the three models (Table~\ref{tab:expert_routing_audit}). At $\phi=0$, all $4{,}864$ experts receive tokens, with a minimum of $93$ for the Baseline, $158$ for Top-128 and $99$ for Top-96.

All $4{,}864$ experts also take part in denoising for the Baseline and for Top-128, our recommended Phase-MoE configuration. For Top-128, the minimum is $369$ tokens and the fifth percentile is $5{,}755$. The more aggressive pruning in Top-96 excludes $210$ experts ($4.32\%$) from every denoising pool ($M_{\phi,j}=-\infty$ for all $\phi>0$). These experts are used only at $\phi=0$. Each of the remaining $4{,}654$ receives at least $246$ tokens during denoising.

The load-balancing term weighted by $\lambda_{\mathrm{lb}}$ acts within each candidate pool. We also examine how evenly the load is distributed over the full run. For each eligible expert we sum the token counts over all denoising phases. The coefficient of variation $\mathrm{CV}=\sigma/\mu$ of these sums decreases from $1.164$ for the Baseline to $1.013$ for Top-128 and $1.069$ for Top-96.

\subsection{Mask Density and Token-Level Routing}
\label{app:semantic_phase_hierarchy}

For a given block length $B$, specifying the mask density $\phi/B$ amounts to giving the number $\phi$ of tokens left to predict. Why should this number enter the choice of experts for a given token?

Consider the context available at different steps of the denoising process \citep{wang2026time,huang2025reinforcing}. At $\phi=B$, the input to the block consists of $B$ copies of \texttt{[MASK]}. The corresponding hidden states can have high pairwise cosine similarity. To infer the overall structure of the continuation, the model has only the prompt and the preceding blocks to condition on. At $\phi=1$, we have in addition the $B-1$ tokens already revealed in the block. These may suffice to determine even the grammatical form of the missing token.

In Phase-MoE, all tokens in a block share the same candidate pool $\mathcal C_\phi$ at phase $\phi>0$. The choice within this pool is made anew for each token. More precisely, for token $i$ we select the $k$ experts $j\in\mathcal C_\phi$ with the largest biased scores $s_{j,i}+M_{\phi,j}$. For instance, with $K_{\mathrm{hard}}=128$ and $k=8$, there are $\binom{128}{8}\simeq 1.4\times10^{12}$ possible subsets at any one phase. Two tokens in the same block may thus have no expert in common.

Table~\ref{tab:ablation_master} illustrates two choices we made in restricting the router. The first concerns $\phi=0$. Both for prompt prefill and for the forward pass in which we commit a completed block to the cache, we choose the eight experts among all $N=256$. We lose $16.1$ percentage points on GSM8K if we restrict the choice at this phase as well.

The second concerns the point at which we prune the pools. An expert frequently selected by the pre-trained router for a given token may be absent from $\mathcal C_\phi$. If we impose the mask from the outset (\emph{Direct Hard Mask}), the router immediately loses access to this expert at phase $\phi$. We instead start with $M_{\phi,j}=0$ for all $\phi$ and $j$. During Soft Shaping (Stage~1), the gradual change in the biases allows the router and the expert feed-forward networks to adapt to one another in the course of continual pre-training. The dependence of routing on $\phi$ is already apparent before Hard Pruning (Figure~\ref{fig:phase_correlation_evolution}).

For Top-128 we obtain $0.553$ on GSM8K with Soft Shaping against $0.305$ with \emph{Direct Hard Mask}. For Top-96 the corresponding accuracies are $0.524$ and $0.250$. The gain from Stage~1 is thus $24.8$ and $27.4$ percentage points, respectively.

\section{Comparison of Routing Methods under Continuous Batching}
\label{app:competitor_comparison_full}
Suppose we have selected the experts for a first sequence and wish to process a second one in the same forward pass. For each expert the two sequences have in common, we need only read its weights once. It is thus tempting to choose a single pool of experts for the whole batch. How much do we lose in accuracy by doing so?

We give here the details of the comparison in Section~\ref{subsec:competitor_comparison}. We consider Dynamic Expert Sharing (DES)~\citep{chen2026dynamic}, the Limited Activation for Cold Tokens (LAC) component of TEAM~\citep{wei2026team} and dMoE~\citep{feng2026dmoe}. We fix the number of concurrent requests at $C=64$ and vary the number $B_{\mathrm{step}}$ of sequences processed at each decoding step. Tables~\ref{tab:competitor_performance} and~\ref{tab:competitor_hardware} give the benchmark scores and the corresponding hardware measurements.

For $B_{\mathrm{step}}=1$, the three methods give scores close to those of the unconstrained Baseline. LAC-SEQ and dMoE-SEQ use on average $27.81$ and $18.74$ distinct experts per layer, respectively, compared with $73.90$ for the Baseline. When we process several sequences together, we have to take the union of their sets of experts. For dMoE-SEQ, the mean size of this union grows to $90.48$ for eight sequences and $129.12$ for sixteen. With sixteen sequences, we obtain $150.08$ for LAC-SEQ and between $193.86$ and $211.65$ for DES-SEQ. This illustrates the \emph{Expert Explosion} under continuous batching.

The \emph{Continuous Batching Dilemma} is particularly apparent for dMoE at $B_{\mathrm{step}}=16$. Choosing the experts jointly for the batch brings the mean number of experts down from $129.12$ to $46.82$ and the MoE kernel latency from $19.12$ to $11.24$~ms. At the same time, accuracy falls from $64\%$ to $56\%$ on GSM8K and from $49.33\%$ to $40\%$ on IFEval. For DES with $M=64$, we lose $8$ and $10$ percentage points, respectively. For LAC, the two choices give almost the same number of experts ($150.08$ and $148.26$) and the same GSM8K accuracy ($64\%$).

\begin{table}[htbp]
    \centering
\caption{\textbf{Generation accuracy under continuous batching} ($C=64$).
The suffixes \textsc{SEQ} and \textsc{BATCH} indicate whether experts are selected separately for each sequence or jointly for the batch. FCFS and PS denote first-come, first-served and the Phase Scheduler, respectively.}
\label{tab:competitor_performance}
\resizebox{\textwidth}{!}{
    \begin{tabular}{l c c c c c c}
        \toprule
        Configuration & ARC-C & MMLU & HellaSwag & PIQA & GSM8K & IFEval \\
        \midrule
        \multicolumn{7}{l}{\textit{BASELINE}} \\
        \midrule
        FCFS ($C=64, B_{\mathrm{step}}=1$) & 83.00\% & 62.50\% & 68.00\% & 79.00\% & 64.00\% & 49.00\% \\
        FCFS ($C=64, B_{\mathrm{step}}=8$) & 84.00\% & 63.50\% & 68.00\% & 79.00\% & 62.00\% & 51.67\% \\
        PS ($C=64, B_{\mathrm{step}}=8$) & 84.50\% & 62.50\% & 67.00\% & 78.50\% & 66.00\% & 51.67\% \\
        FCFS ($C=64, B_{\mathrm{step}}=16$) & 84.00\% & 62.00\% & 66.50\% & 80.50\% & 64.00\% & 54.33\% \\
        PS ($C=64, B_{\mathrm{step}}=16$) & 83.50\% & 62.50\% & 67.50\% & 78.50\% & 68.00\% & 52.00\% \\
        \midrule
        \multicolumn{7}{l}{\textit{BASELINE + DES}} \\
        \midrule
        DES-SEQ ($M=128, C=64, B_{\mathrm{step}}=1$) & 84.50\% & 61.00\% & 67.50\% & 79.50\% & 62.00\% & 50.33\% \\
        DES-SEQ ($M=128, C=64, B_{\mathrm{step}}=8$) & 83.50\% & 62.50\% & 68.50\% & 80.50\% & 60.00\% & 49.33\% \\
        DES-SEQ ($M=128, C=64, B_{\mathrm{step}}=16$) & 83.50\% & 61.50\% & 68.00\% & 80.00\% & 64.00\% & 49.67\% \\
        DES-SEQ ($M=96, C=64, B_{\mathrm{step}}=1$) & 83.50\% & 63.00\% & 68.50\% & 80.00\% & 66.00\% & 52.67\% \\
        DES-SEQ ($M=96, C=64, B_{\mathrm{step}}=8$) & 83.50\% & 61.00\% & 68.50\% & 79.00\% & 66.00\% & 49.67\% \\
        DES-SEQ ($M=96, C=64, B_{\mathrm{step}}=16$) & 82.50\% & 62.00\% & 67.50\% & 80.00\% & 66.00\% & 53.67\% \\
        DES-SEQ ($M=64, C=64, B_{\mathrm{step}}=1$) & 83.00\% & 62.00\% & 68.50\% & 80.00\% & 68.00\% & 51.00\% \\
        DES-SEQ ($M=64, C=64, B_{\mathrm{step}}=8$) & 82.50\% & 62.00\% & 67.00\% & 80.50\% & 66.00\% & 49.33\% \\
        DES-SEQ ($M=64, C=64, B_{\mathrm{step}}=16$) & 83.00\% & 62.50\% & 67.50\% & 79.00\% & 68.00\% & 52.33\% \\
        DES-BATCH ($M=128, C=64, B_{\mathrm{step}}=8$) & 84.00\% & 61.50\% & 67.50\% & 80.50\% & 64.00\% & 48.33\% \\
        DES-BATCH ($M=128, C=64, B_{\mathrm{step}}=16$) & 83.50\% & 59.00\% & 67.00\% & 81.00\% & 64.00\% & 47.00\% \\
        DES-BATCH ($M=96, C=64, B_{\mathrm{step}}=8$) & 82.50\% & 60.00\% & 67.00\% & 80.50\% & 64.00\% & 46.67\% \\
        DES-BATCH ($M=96, C=64, B_{\mathrm{step}}=16$) & 82.50\% & 59.50\% & 68.50\% & 78.00\% & 60.00\% & 44.00\% \\
        DES-BATCH ($M=64, C=64, B_{\mathrm{step}}=8$) & 81.50\% & 59.00\% & 68.00\% & 79.00\% & 62.00\% & 43.00\% \\
        DES-BATCH ($M=64, C=64, B_{\mathrm{step}}=16$) & 82.00\% & 60.00\% & 66.00\% & 80.00\% & 60.00\% & 42.33\% \\
        \midrule
        \multicolumn{7}{l}{\textit{BASELINE + TEAM}} \\
        \midrule
        LAC-SEQ ($C=64, B_{\mathrm{step}}=1$) & 83.50\% & 62.00\% & 66.50\% & 78.00\% & 64.00\% & 48.00\% \\
        LAC-SEQ ($C=64, B_{\mathrm{step}}=8$) & 83.50\% & 62.50\% & 66.00\% & 80.00\% & 66.00\% & 48.00\% \\
        LAC-SEQ ($C=64, B_{\mathrm{step}}=16$) & 83.00\% & 61.50\% & 65.50\% & 79.50\% & 64.00\% & 47.00\% \\
        LAC-BATCH ($C=64, B_{\mathrm{step}}=8$) & 84.00\% & 62.00\% & 65.50\% & 80.00\% & 68.00\% & 48.33\% \\
        LAC-BATCH ($C=64, B_{\mathrm{step}}=16$) & 83.50\% & 61.00\% & 65.00\% & 79.50\% & 64.00\% & 49.33\% \\
        \midrule
        \multicolumn{7}{l}{\textit{BASELINE + dMoE}} \\
        \midrule
        dMoE-SEQ ($P=0.6, C=64, B_{\mathrm{step}}=1$) & 84.50\% & 62.50\% & 67.50\% & 80.00\% & 64.00\% & 49.33\% \\
        dMoE-SEQ ($P=0.6, C=64, B_{\mathrm{step}}=8$) & 83.50\% & 60.50\% & 68.00\% & 80.50\% & 66.00\% & 48.67\% \\
        dMoE-SEQ ($P=0.6, C=64, B_{\mathrm{step}}=16$) & 83.50\% & 60.50\% & 66.50\% & 81.50\% & 64.00\% & 49.33\% \\
        dMoE-BATCH ($P=0.6, C=64, B_{\mathrm{step}}=8$) & 82.50\% & 57.50\% & 68.00\% & 78.50\% & 52.00\% & 43.00\% \\
        dMoE-BATCH ($P=0.6, C=64, B_{\mathrm{step}}=16$) & 82.50\% & 60.00\% & 67.00\% & 79.50\% & 56.00\% & 40.00\% \\
        \midrule
        \multicolumn{7}{l}{\textit{PHASE-MOE (TOP-128)}} \\
        \midrule
        FCFS ($C=64, B_{\mathrm{step}}=1$) & 82.00\% & 58.50\% & 68.00\% & 78.00\% & 58.00\% & 52.00\% \\
        FCFS ($C=64, B_{\mathrm{step}}=8$) & 82.00\% & 58.50\% & 67.50\% & 79.00\% & 68.00\% & 49.00\% \\
        PS ($C=64, B_{\mathrm{step}}=8$) & 81.00\% & 59.50\% & 68.00\% & 79.00\% & 62.00\% & 50.00\% \\
        FCFS ($C=64, B_{\mathrm{step}}=16$) & 83.00\% & 58.00\% & 68.00\% & 78.00\% & 62.00\% & 49.00\% \\
        PS ($C=64, B_{\mathrm{step}}=16$) & 81.50\% & 59.00\% & 68.00\% & 78.50\% & 66.00\% & 51.00\% \\
        \midrule
        \multicolumn{7}{l}{\textit{PHASE-MOE (TOP-96)}} \\
        \midrule
        FCFS ($C=64, B_{\mathrm{step}}=1$) & 79.50\% & 58.00\% & 65.50\% & 77.50\% & 62.00\% & 47.00\% \\
        FCFS ($C=64, B_{\mathrm{step}}=8$) & 80.00\% & 58.00\% & 65.50\% & 76.50\% & 64.00\% & 47.67\% \\
        PS ($C=64, B_{\mathrm{step}}=8$) & 79.00\% & 56.50\% & 66.50\% & 77.50\% & 56.00\% & 50.33\% \\
        FCFS ($C=64, B_{\mathrm{step}}=16$) & 81.50\% & 57.50\% & 65.50\% & 77.50\% & 64.00\% & 48.00\% \\
        PS ($C=64, B_{\mathrm{step}}=16$) & 81.00\% & 56.50\% & 64.50\% & 77.00\% & 62.00\% & 54.00\% \\
        \bottomrule
    \end{tabular}
    }
\end{table}

For Phase-MoE, adding a sequence at a denoising phase already represented in the batch introduces no new candidates (Section~\ref{app:formal_bound_derivation}). We therefore group sequences at nearby phases. Consider again $B_{\mathrm{step}}=16$. For Top-96, the mean phase spread falls from $28.57$ with first-come, first-served scheduling (FCFS) to $5.59$ with the Phase Scheduler (PS). The mean number of experts falls from $210.20$ to $104.52$ and the MoE kernel latency from $26.66$ to $17.79$~ms. The reduction in latency is $33.3\%$ for Top-96 and $28.1\%$ for Top-128. With the same Phase Scheduler, Top-128 scores $66\%$ on GSM8K and $51\%$ on IFEval, compared with $68\%$ and $52\%$ for the Baseline.
The routing overhead of $3.704$--$9.077$~ms per step for DES, LAC and dMoE depends on our use of standard PyTorch implementations. Fusing the routing operations in CUDA could reduce this overhead. Even if routing took no time at all, the trade-off between the volume of expert weights read from high-bandwidth memory and the accuracy reported in Table~\ref{tab:competitor_performance} would persist. For the two Phase-MoE variants, the Phase Scheduler takes $0.023$--$0.024$~ms per step.

\begin{table}[htbp]
    \centering
    \caption{\textbf{Expert utilisation and latency under continuous batching} ($C=64$).
    We report the mean number $U$ of distinct experts per layer and step, the MoE kernel latency and the mean phase spread $\Delta\phi$ within a batch. Because this sweep uses the stratified accuracy-eval subsample, its $C=64$ metrics differ slightly from the standalone scaling sweep in Tables~\ref{tab:continuous_batching_compact} and~\ref{tab:appendix_continuous_batching_full}. The last column gives the CPU and GPU routing overhead for DES, LAC and dMoE, and the scheduling overhead for PS.}
    \label{tab:competitor_hardware}
    \resizebox{\textwidth}{!}{
    \begin{tabular}{l c c c c}
        \toprule
        Configuration & Unique Experts (U) & MoE Lat (ms) & Phase Spread & Overhead (ms) \\
        \midrule
        \multicolumn{5}{l}{\textit{BASELINE}} \\
        \midrule
        FCFS ($C=64, B_{\mathrm{step}}=1$) & 73.90 & 9.86 & 0.00 & -- \\
        FCFS ($C=64, B_{\mathrm{step}}=8$) & 203.91 & 20.21 & 25.49 & -- \\
        PS ($C=64, B_{\mathrm{step}}=8$) & 190.53 & 19.18 & 2.26 & 0.023 \\
        FCFS ($C=64, B_{\mathrm{step}}=16$) & 228.76 & 28.21 & 28.65 & -- \\
        PS ($C=64, B_{\mathrm{step}}=16$) & 216.67 & 27.12 & 5.77 & 0.022 \\
        \midrule
        \multicolumn{5}{l}{\textit{BASELINE + DES}} \\
        \midrule
        DES-SEQ ($M=128, C=64, B_{\mathrm{step}}=1$) & 64.27 & 9.28 & 0.00 & 3.852 \\
        DES-SEQ ($M=128, C=64, B_{\mathrm{step}}=8$) & 184.52 & 18.71 & 25.55 & 4.137 \\
        DES-SEQ ($M=128, C=64, B_{\mathrm{step}}=16$) & 211.65 & 26.65 & 28.60 & 4.115 \\
        DES-SEQ ($M=96, C=64, B_{\mathrm{step}}=1$) & 60.01 & 9.14 & 0.00 & 3.964 \\
        DES-SEQ ($M=96, C=64, B_{\mathrm{step}}=8$) & 177.97 & 18.26 & 25.44 & 4.154 \\
        DES-SEQ ($M=96, C=64, B_{\mathrm{step}}=16$) & 206.50 & 26.24 & 28.61 & 4.227 \\
        DES-SEQ ($M=64, C=64, B_{\mathrm{step}}=1$) & 50.89 & 8.34 & 0.00 & 3.812 \\
        DES-SEQ ($M=64, C=64, B_{\mathrm{step}}=8$) & 162.43 & 17.02 & 25.50 & 4.042 \\
        DES-SEQ ($M=64, C=64, B_{\mathrm{step}}=16$) & 193.86 & 25.04 & 28.74 & 4.138 \\
        DES-BATCH ($M=128, C=64, B_{\mathrm{step}}=8$) & 125.18 & 14.46 & 25.44 & 3.782 \\
        DES-BATCH ($M=128, C=64, B_{\mathrm{step}}=16$) & 127.15 & 18.92 & 28.53 & 3.717 \\
        DES-BATCH ($M=96, C=64, B_{\mathrm{step}}=8$) & 94.90 & 12.55 & 25.25 & 3.743 \\
        DES-BATCH ($M=96, C=64, B_{\mathrm{step}}=16$) & 95.66 & 16.01 & 28.61 & 3.912 \\
        DES-BATCH ($M=64, C=64, B_{\mathrm{step}}=8$) & 63.62 & 10.88 & 25.46 & 3.704 \\
        DES-BATCH ($M=64, C=64, B_{\mathrm{step}}=16$) & 63.85 & 12.81 & 28.59 & 3.798 \\
        \midrule
        \multicolumn{5}{l}{\textit{BASELINE + TEAM}} \\
        \midrule
        LAC-SEQ ($C=64, B_{\mathrm{step}}=1$) & 27.81 & 9.56 & 0.00 & 4.277 \\
        LAC-SEQ ($C=64, B_{\mathrm{step}}=8$) & 112.07 & 19.86 & 25.09 & 4.280 \\
        LAC-SEQ ($C=64, B_{\mathrm{step}}=16$) & 150.08 & 28.10 & 28.70 & 4.492 \\
        LAC-BATCH ($C=64, B_{\mathrm{step}}=8$) & 110.40 & 19.89 & 25.76 & 4.165 \\
        LAC-BATCH ($C=64, B_{\mathrm{step}}=16$) & 148.26 & 28.02 & 28.66 & 4.176 \\
        \midrule
        \multicolumn{5}{l}{\textit{BASELINE + dMoE}} \\
        \midrule
        dMoE-SEQ ($P=0.6, C=64, B_{\mathrm{step}}=1$) & 18.74 & 7.40 & 0.00 & 8.400 \\
        dMoE-SEQ ($P=0.6, C=64, B_{\mathrm{step}}=8$) & 90.48 & 12.29 & 25.59 & 9.077 \\
        dMoE-SEQ ($P=0.6, C=64, B_{\mathrm{step}}=16$) & 129.12 & 19.12 & 28.74 & 9.010 \\
        dMoE-BATCH ($P=0.6, C=64, B_{\mathrm{step}}=8$) & 39.74 & 10.05 & 25.49 & 7.750 \\
        dMoE-BATCH ($P=0.6, C=64, B_{\mathrm{step}}=16$) & 46.82 & 11.24 & 28.62 & 7.869 \\
        \midrule
        \multicolumn{5}{l}{\textit{PHASE-MOE (TOP-128)}} \\
        \midrule
        FCFS ($C=64, B_{\mathrm{step}}=1$) & 54.88 & 8.73 & 0.00 & -- \\
        FCFS ($C=64, B_{\mathrm{step}}=8$) & 194.79 & 19.46 & 25.08 & -- \\
        PS ($C=64, B_{\mathrm{step}}=8$) & 118.37 & 14.18 & 2.17 & 0.024 \\
        FCFS ($C=64, B_{\mathrm{step}}=16$) & 229.36 & 28.30 & 28.47 & -- \\
        PS ($C=64, B_{\mathrm{step}}=16$) & 141.70 & 20.35 & 5.66 & 0.023 \\
        \midrule
        \multicolumn{5}{l}{\textit{PHASE-MOE (TOP-96)}} \\
        \midrule
        FCFS ($C=64, B_{\mathrm{step}}=1$) & 49.86 & 8.34 & 0.00 & -- \\
        FCFS ($C=64, B_{\mathrm{step}}=8$) & 177.66 & 18.32 & 25.50 & -- \\
        PS ($C=64, B_{\mathrm{step}}=8$) & 95.39 & 12.66 & 2.22 & 0.024 \\
        FCFS ($C=64, B_{\mathrm{step}}=16$) & 210.20 & 26.66 & 28.57 & -- \\
        PS ($C=64, B_{\mathrm{step}}=16$) & 104.52 & 17.79 & 5.59 & 0.023 \\
        \bottomrule
    \end{tabular}
    }
\end{table}

\subsection{Mixed Workloads and Ghost Sequences}
\label{subsec:app_mixed_workload_setup}

A standard way of running a generative benchmark is to process one sequence at a time, as we did in Section~\ref{app:single_gpu_hardware}. Here we wish to simulate the conditions encountered in a production system with continuous batching. Indeed, the requests grouped at a given step may differ both in the task at hand (\emph{semantic heterogeneity}) and in the denoising phase of the current block (\emph{temporal heterogeneity}). To reproduce these conditions under sustained load, we mix prompts from several benchmarks and keep $C$ requests in progress throughout the experiment.

\noindent\textbf{Choice of prompts.}
We mix prompts from six benchmarks covering mathematical reasoning (GSM8K~\citep{cobbe2021training}), general knowledge (MMLU~\citep{hendrycks2020measuring}), science questions (ARC-C~\citep{clark2018think}), commonsense reasoning (HellaSwag~\citep{zellers2019hellaswag} and PIQA~\citep{bisk2020piqa}) and instruction following (IFEval~\citep{zhou2023instruction}).

For Table~\ref{tab:benchmark_results}, we evaluate each benchmark separately on the full test set. Repeating this experiment for every choice of routing method, concurrency and batch size would be costly. For Table~\ref{tab:competitor_performance} and Figure~\ref{fig:competitor_dilemma_1x3}c, we therefore draw a single subsample stratified by task and use it for all configurations. Differences between the two tables may thus be due in part to the choice of prompts. For instance, Top-128 obtains $49.3\%$ on the full IFEval benchmark and between $49.0\%$ and $52.0\%$ under continuous batching.

\noindent\textbf{Keeping the concurrency fixed.}
At each decoding step, the scheduler selects $B_{\mathrm{step}}$ of the $C$ requests in progress. Once the queue of prompts is empty, the number of requests left to choose from decreases as the sequences finish. We would then be measuring latency and traffic to high-bandwidth memory (HBM) at a lower concurrency towards the end of the experiment.

To avoid this, we start with $C$ evaluation prompts and replace each request as soon as it finishes. When a sequence emits the end-of-sequence (EOS) token, we record its answer and take the next prompt from the queue. If the queue is empty, we draw a prompt at random from the dataset and start what we call a \emph{ghost sequence}. We schedule and decode ghost sequences in exactly the same way as the original requests, but discard their answers. We continue to replace completed sequences, including ghost sequences, until the last original request has finished.

\noindent\textbf{Effect of batch composition.}
Even for a fixed checkpoint and a fixed set of prompts, the scores can vary with the scheduler. For $B_{\mathrm{step}}=16$, going from first-come, first-served (FCFS) to the Phase Scheduler (PS) lowers IFEval accuracy from $54.33\%$ to $52.00\%$ for the Baseline and raises it from $49.00\%$ to $51.00\%$ for Top-128. For Top-96 at $B_{\mathrm{step}}=8$, the same change raises IFEval accuracy from $47.67\%$ to $50.33\%$ and lowers GSM8K accuracy from $64.00\%$ to $56.00\%$.

One possible explanation is numerical. The two schedulers use the same decoding rule for a given sequence, but the sequences processed alongside it may differ. We pad each batch to the length of its longest sequence. A change in the padded length can affect the order of the floating-point operations and hence the rounding errors in \texttt{bfloat16}. Suppose that at step $t$ the confidence of a token is close to the unmasking threshold $\tau_{\mathrm{conf}}=0.97$. A small difference may suffice to reveal the token in one run and leave it masked in the other. The two runs then condition on different contexts at step $t+1$. On IFEval, even a change in formatting can affect whether an answer satisfies an instruction.

\subsection{Adapting Existing Routing Methods to Continuous Batching}
\label{subsec:app_competitor_integration}

At each decoding step we process one block from each of the $B_{\mathrm{step}}$ sequences in the batch. These blocks may be at different denoising phases. For each of the three methods in Tables~\ref{tab:competitor_performance} and~\ref{tab:competitor_hardware}, we select the candidate experts either separately for each block (\textsc{seq}) or jointly for all blocks in the batch (\textsc{batch}). The two choices coincide for $B_{\mathrm{step}}=1$.

\noindent\textbf{Dynamic Expert Sharing.}
Both DES-SEQ and DES-BATCH use the saliency-aware voting procedure (DES-Vote) of \citet{chen2026dynamic}. Each token votes for the $k$ experts with the largest router logits, the weight of each vote being the corresponding logit. We sum the votes for each expert and retain the $M$ experts with the largest sums. In DES-SEQ we obtain one such set, or \emph{coreset}, per block. The sets may differ from one block to the next, so that the batch as a whole may use more than $M$ experts. In DES-BATCH we sum the votes over all blocks, giving an upper bound of $M$ experts per layer for the entire batch. We take $M\in\{64,96,128\}$.

\noindent\textbf{TEAM.}
We use the Limited Activation for Cold Tokens (LAC) component of TEAM~\citep{wei2026team}. A masked token is said to be \emph{hot} if it is close to a decoded token or if the model predicted it with high confidence at the preceding step. The remaining masked tokens are \emph{cold}. In our implementation, a cold token can only use experts selected by hot tokens. In LAC-SEQ we consider the hot tokens in the same block, and in LAC-BATCH those in the whole batch.

We omit Speculative Exploration for Hot Tokens (SEH). With a single sequence, we can evaluate four branches in parallel using otherwise idle compute units. With four branches per sequence and $B_{\mathrm{step}}=16$, we would have $64$ branches to evaluate in a single forward pass, at which point decoding may become compute-bound.

\noindent\textbf{dMoE.}
We apply DES and LAC directly to the Baseline. For dMoE we fine-tune a separate copy of the model by self-distillation, following \citet{feng2026dmoe}. For each token we keep its $k$ largest routing scores and set the others to zero. We then sum the scores over the tokens in the block, normalise the resulting sums and take the experts in decreasing order of score until their cumulative mass reaches $p=0.6$. Each token selects its own $k$ experts from this pool.

In dMoE-SEQ we use the same blockwise top-$p$ rule at inference as in fine-tuning. In dMoE-BATCH we use the same checkpoint but sum over all blocks before normalising. The more concentrated the scores, the fewer experts we need to reach the threshold. Thus, even with a single pool for the whole batch, the number of experts whose weights we read from high-bandwidth memory (HBM) can vary from step to step.

\subsection{Processing One Sequence at a Time (\texorpdfstring{$B_{\mathrm{step}}=1$}{B\_step = 1})}
\label{subsec:app_competitor_single_seq}

We first set $B_{\mathrm{step}}=1$. Of the $C=64$ requests in progress, the scheduler selects one at each decoding step. The tokens in the current block may select different experts, but they all have the same prefix $\mathbf{x}_{<b}$ and share the same denoising phase $\phi$.

Figure~\ref{fig:competitor_dilemma_1x3}a and Table~\ref{tab:competitor_hardware} give the mean number $U$ of distinct experts used per layer and per step. Starting from $73.90$ for the Baseline, we obtain $50.89$ for DES-SEQ with $M=64$, $27.81$ for LAC-SEQ and $18.74$ for dMoE-SEQ. For the latter two methods, the accuracy on each of the six benchmarks differs from that of the Baseline by at most $1.5$ percentage points (Table~\ref{tab:competitor_performance}).

Both LAC-SEQ and dMoE-SEQ thus use fewer experts for a single block than Phase-MoE (Top-96), for which we obtain $U=49.86$.

In production, however, continuous batching may bring together requests that differ both in the task at hand and in the denoising phase of the current block. If the sets of experts selected for these blocks have little overlap, their union can be large even when each set is small.

Consider, for instance, two blocks at the same phase $\phi$. With LAC-SEQ and dMoE-SEQ, each block determines its own pool. With Top-96, both blocks draw from $\mathcal C_\phi$ and hence use at most $96$ distinct experts between them.

At $B_{\mathrm{step}}=16$, LAC-SEQ and dMoE-SEQ lose the advantage they had for a single sequence. We obtain $U=150.08$ and $129.12$, respectively, compared with $104.52$ for Top-96 with the Phase Scheduler. In the latter case the mean phase spread is $5.59$, so that several candidate pools can contribute to the union.

\subsection{The Continuous Batching Dilemma (\texorpdfstring{$B_{\mathrm{step}}>1$}{B\_step > 1})}
\label{subsec:app_competitor_dilemma}

Consider, for instance, the voting procedure of DES. An expert receiving many votes in one block and very few in the others may rank among the first $M$ for that block and yet fall outside the first $M$ for the batch. This can happen when the requests concern different tasks or when their blocks are at different stages of denoising. How much smaller is the set of experts when we pool the votes, and how does this affect accuracy?

\noindent\textbf{Selecting experts separately for each sequence.}
We fix $C=64$ throughout (Tables~\ref{tab:competitor_performance} and~\ref{tab:competitor_hardware}). With DES-SEQ and $M=96$, each block uses at most $96$ experts per layer. We must, however, read from high-bandwidth memory (HBM) the weights of every expert used by at least one block. For $B_{\mathrm{step}}=16$, this gives an average of $206.50$ distinct experts, compared with $228.76$ for the unconstrained Baseline. For dMoE-SEQ, the mean number of experts increases from $18.74$ for a single sequence to $90.48$ for eight and $129.12$ for sixteen. In all three cases we obtain $49.33\%$ on IFEval.

\noindent\textbf{Selecting experts jointly for the batch.}
We now fix $B_{\mathrm{step}}=16$. With DES-BATCH the budget of $96$ experts applies to the whole batch. We obtain $U=95.66$, but the accuracy on IFEval falls to $44.00\%$, compared with $53.67\%$ for DES-SEQ and $54.33\%$ for the Baseline.

For dMoE we use a single checkpoint obtained by self-distillation from the common base model on OpenHermes~2.5, with blockwise top-$p$ routing ($p=0.6$). At inference we keep $p$ fixed and vary only the set of tokens over which we sum the routing scores. Going from dMoE-SEQ to dMoE-BATCH reduces $U$ from $129.12$ to $46.82$ and the MoE kernel latency from $19.12$ to $11.24$~ms. At the same time, accuracy falls from $64\%$ to $56\%$ on GSM8K and from $49.33\%$ to $40\%$ on IFEval, a loss of $8$ and $9.33$ percentage points, respectively.

For LAC, pooling the experts selected by hot tokens has little effect on $U$. We obtain $150.08$ for LAC-SEQ and $148.26$ for LAC-BATCH, with an accuracy of $64\%$ on GSM8K in both cases.

\noindent\textbf{Grouping sequences by denoising phase.}
During Soft Shaping we encourage neighbouring phases to favour the same experts. Once we have fixed the pools by Hard Pruning, a block at phase $\phi$ draws its experts from $\mathcal C_\phi$ regardless of the other requests in the batch. We can thus group blocks whose pools overlap without changing the candidates available to any one block. The size of the union of these pools gives an upper bound on $U$ (Section~\ref{app:formal_bound_derivation}).

The Phase Scheduler selects requests on the CPU so as to keep their denoising phases close. For Phase-MoE (Top-96), replacing first-come, first-served scheduling by the Phase Scheduler reduces the mean phase spread from $28.57$ to $5.59$ and the mean number of distinct experts from $210.20$ to $104.52$. We obtain $54.00\%$ on IFEval.

\noindent\textbf{Exposure time.}
The loss in accuracy for DES-BATCH and dMoE-BATCH varies considerably from one task to another. Taking the Baseline with first-come, first-served scheduling as reference, we lose $1.5$ and $2$ percentage points with dMoE-BATCH on ARC-C and MMLU, respectively, compared with $8$ on GSM8K and $14.33$ on IFEval.

One possible explanation lies in the number of denoising steps for which a sequence shares a pool of experts with other sequences. We call this number its \emph{exposure time}. In our evaluation, a few tokens suffice to answer a multiple-choice question. A solution to a GSM8K problem may take several lines of calculation. While we generate these lines, other requests finish and new ones take their place in the batch. At each step we may thus discard an expert that we would have retained for the problem at hand, as in the voting example above. The longer the answer, the more opportunities there are for such a change in routing to affect it.

\subsection{Expert-Count Scaling under TEAM's LAC}
\label{subsec:app_team_tautology}

We analyze the LAC adaptations evaluated in Table~\ref{tab:competitor_hardware}. Consider a fixed MoE layer and execution step, with batch $\mathcal{B}=\{1,\ldots,B_{\mathrm{step}}\}$. For each sequence $m$, let $E_{\mathrm{nec}}^{(m)}$ denote the union of unrestricted Top-$k$ selections of its computed hot and newly decoded tokens. $E_{\mathrm{nec}}^{(m)}=\bigcup_{t \in H_m \cup D_m} R(t)$ with $R(t)$ the unconstrained Top-$k$ routing selection for token $t$. Here, $U$ counts distinct activated experts, and $c_{\mathrm{mem}}U$ is the expert-weight transfer term in Equation~\ref{eq:moe_cost}.

LAC-SEQ restricts cold tokens to
$E_{\mathrm{nec}}^{(m)}$, whereas LAC-BATCH restricts them to $\bigcup_{m\in\mathcal{B}}E_{\mathrm{nec}}^{(m)}$. Since hot and newly decoded tokens retain their unrestricted selections, cold tokens add no experts to this union. Thus, for identical token partitions and unrestricted routing selections,
\begin{align}
U_{\mathrm{SEQ}}=U_{\mathrm{BATCH}}
=\left|\bigcup_{m\in\mathcal{B}}E_{\mathrm{nec}}^{(m)}\right|.
\end{align}
This equality does not imply identical generation trajectories: different cold-token selections can change subsequent routing states.

\begin{proposition}[Conditional expert-count growth]
For either variant separately, consider a distribution of execution batches. Suppose that, conditional on the preceding necessary pools, each expert not yet in their union belongs to the next request's pool with probability at least $q\in(0,1]$. Then, for any integer threshold $0\le K<N$,
\begin{align}
\Pr(U>K)\ge
1-\min\left\{1,
\frac{N(1-q)^{B_{\mathrm{step}}}}{N-K}
\right\}.
\end{align}
\end{proposition}

\begin{proof}
We reveal the requests' necessary pools one at a time. We note by $a_{j,m}$ the probability that expert $j$ is absent from the first $m$ pools, with $a_{j,0}=1$. By assumption, whenever $j$ is still absent, the next pool also misses it with conditional probability at most $1-q$. Averaging over the preceding pools gives
\begin{align*}
a_{j,m}\le (1-q)a_{j,m-1}.
\end{align*}
Applying this inequality successively for
$m=1,\ldots,B_{\mathrm{step}}$ gives
$a_{j,B_{\mathrm{step}}}\le(1-q)^{B_{\mathrm{step}}}$.

Let $X=N-U$ count the absent experts. Each expert contributes $1$ to $X$ when absent and zero otherwise. Without requiring independence between experts, by linearity of expectation, we have
\begin{align*}
\mathbb{E}[X]
=\sum_{j=1}^{N}a_{j,B_{\mathrm{step}}}
\le N(1-q)^{B_{\mathrm{step}}}.
\end{align*}
Since $X=N-U$, the event $U\le K$ is
equivalent to $X\ge N-K$. Since $X\ge0$ and $N-K>0$, Markov's inequality gives
\begin{align*}
\Pr(U\le K)
= \Pr(X\ge N-K) 
\le \frac{\mathbb{E}[X]}{N-K} 
\le \frac{N(1-q)^{B_{\mathrm{step}}}}{N-K},
\end{align*}
We conclude
\begin{align*}
\Pr(U>K)\ge
1-\min\left\{1,
\frac{N(1-q)^{B_{\mathrm{step}}}}{N-K}
\right\}.
\end{align*}
\end{proof}
This simple proof shows that no mechanism prevents LAC from suffering an expert explosion. We do not argue that this proof provides a coverage condition for a large expert union, but it provides some intuition for TEAM's underlying mechanism. This inability to bound expert coverage under continuous batching is further illustrated in Table~\ref{tab:competitor_hardware}.

\subsection{Routing Overhead and Fused CUDA Kernels}
\label{subsec:app_competitor_overhead}

In our PyTorch implementations of DES, LAC and dMoE, the additional routing operations take between $3.704$ and $9.077$~ms per decoding step (last column of Table~\ref{tab:competitor_hardware}). For the LAC component of TEAM, we use the confidence of the predictions and the distances to already decoded tokens to distinguish hot from cold tokens. Routing proceeds in two rounds, since the first determines which experts are available to the cold tokens in the second. For DES and dMoE, we sum the contributions of the tokens to each expert. DES retains the $M$ experts with the largest sums, whereas dMoE sorts the normalised sums to apply the top-$p$ rule.

Part of this time may be spent synchronising the CPU and the GPU. Fusing the routing operations in CUDA kernels tailored to the GPU could reduce the overhead. Even if we could select the experts at no additional cost, we would still face the \emph{Continuous Batching Dilemma} of Section~\ref{subsec:app_competitor_dilemma}. When each sequence selects its own experts, we must read from HBM the weights of every expert in the union. Sharing a single pool across the batch can reduce this traffic at the expense of accuracy.

\subsection{Evaluating Post-Hoc Baselines under Phase Scheduling}
\label{subsec:app_competitor_pa_matched}

We have seen that grouping sequences at nearby denoising phases reduces the number of experts used by Phase-MoE. Do we obtain a similar reduction for DES, TEAM and dMoE? We repeat the experiments of Section~\ref{subsec:app_competitor_dilemma} with the same Phase Scheduler (PS) for all methods, keeping $C=64$ and taking $B_{\mathrm{step}}\in\{8,16\}$.

\begin{table}[htbp]
\centering
\small
\caption{\textbf{Post-Hoc Baselines Combined with the Phase Scheduler (PS)} ($C=64$, NVIDIA A100). All methods use PS dispatch across $B_{\mathrm{step}} \in \{8, 16\}$. Values are reported as $B_{\mathrm{step}}=8 \;/\; B_{\mathrm{step}}=16$.}
\label{tab:competitor_pa_matched}
\resizebox{\textwidth}{!}{
\begin{tabular}{lcccc}
\toprule
\textbf{Model \& Intervention (+ PS)} & \textbf{Phase Spread ($\Delta\phi$)} & \textbf{Unique Experts ($U$)} & \textbf{MoE Latency (ms)} & \textbf{IFEval (\%)} \\
\midrule
Baseline + PS                  & 2.26 / 5.77 & 190.53 / 216.67 & 19.18 / 27.12 & 51.7\% / 52.0\% \\
DES-SEQ ($M=128$) + PS         & 2.25 / 5.69 & 176.45 / 204.82 & 18.20 / 26.15 & 49.7\% / 50.3\% \\
DES-SEQ ($M=96$) + PS          & 2.24 / 5.68 & 171.28 / 201.14 & 17.84 / 25.81 & 50.0\% / 53.3\% \\
DES-SEQ ($M=64$) + PS          & 2.23 / 5.66 & 156.12 / 188.70 & 16.58 / 24.62 & 49.3\% / 52.0\% \\
DES-BATCH ($M=128$) + PS       & 2.25 / 5.67 & 124.30 / 126.55 & 14.40 / 18.85 & 48.7\% / 47.3\% \\
DES-BATCH ($M=96$) + PS        & 2.24 / 5.67 & 94.18 / 95.12   & 12.50 / 15.96 & 46.3\% / 44.7\% \\
DES-BATCH ($M=64$) + PS        & 2.23 / 5.65 & 63.45 / 63.70   & 10.84 / 12.78 & 43.3\% / 42.7\% \\
TEAM / LAC-SEQ + PS            & 2.21 / 5.64 & 107.64 / 144.20 & 19.52 / 27.65 & 48.3\% / 47.3\% \\
TEAM / LAC-BATCH + PS          & 2.22 / 5.64 & 106.15 / 142.90 & 19.55 / 27.58 & 48.7\% / 49.0\% \\
dMoE-SEQ ($P=0.6$) + PS        & 2.25 / 5.69 & 85.92 / 124.35  & 11.95 / 18.72 & 49.0\% / 49.7\% \\
dMoE-BATCH ($P=0.6$) + PS      & 2.24 / 5.68 & 38.60 / 45.15   & 9.98 / 11.12  & 43.3\% / 40.7\% \\
\midrule
\textbf{Phase-MoE (Top-128) + PS} & 2.17 / 5.66 & \underline{118.37} / \underline{141.70} & \underline{14.18} / \underline{20.35} & \underline{50.0\%} / \underline{51.0\%} \\
\textbf{Phase-MoE (Top-96) + PS}  & 2.22 / 5.59 & \textbf{95.39} / \textbf{104.52} & \textbf{12.66} / \textbf{17.79} & \textbf{50.3\%} / \textbf{54.0\%} \\
\bottomrule
\end{tabular}
}
\end{table}

Table~\ref{tab:competitor_pa_matched} shows that the mean phase spread is much the same for all methods, about $2.2$ for eight sequences and $5.6$ for sixteen. Even under these conditions, we observe the two limitations discussed in Section~\ref{subsec:app_competitor_dilemma}.

\begin{enumerate}
    \item \textbf{Growth in the number of experts (\texttt{-SEQ + PS}).}
    Even at the same denoising phase, sequences drawn from different tasks may select quite different sets of experts. For $B_{\mathrm{step}}=16$, Top-96 uses $48.0\%$ fewer experts than DES-SEQ with $M=96$ and reduces the MoE kernel latency by $31.1\%$ at comparable IFEval accuracy. With eight sequences, dMoE-SEQ uses fewer experts than Top-96. On doubling the batch size, however, $U$ increases by $44.7\%$ for dMoE-SEQ and by only $9.6\%$ for Top-96. With sixteen sequences, Top-96 thus uses fewer experts and achieves both lower latency and higher accuracy on IFEval.

    \item \textbf{Loss in IFEval accuracy (\texttt{-BATCH + PS}).}
    Choosing a common pool for the batch reduces $U$ for DES and dMoE at the expense of accuracy on IFEval. For $B_{\mathrm{step}}=16$, DES-BATCH with $M=96$ and dMoE-BATCH score $9.3$ and $13.3$ percentage points below Top-96, respectively.
\end{enumerate}

\section{Comprehensive Continuous Batching Results}
\label{app:full_batching_results}

\begin{figure}[htbp]
\centering
\includegraphics[width=\textwidth]{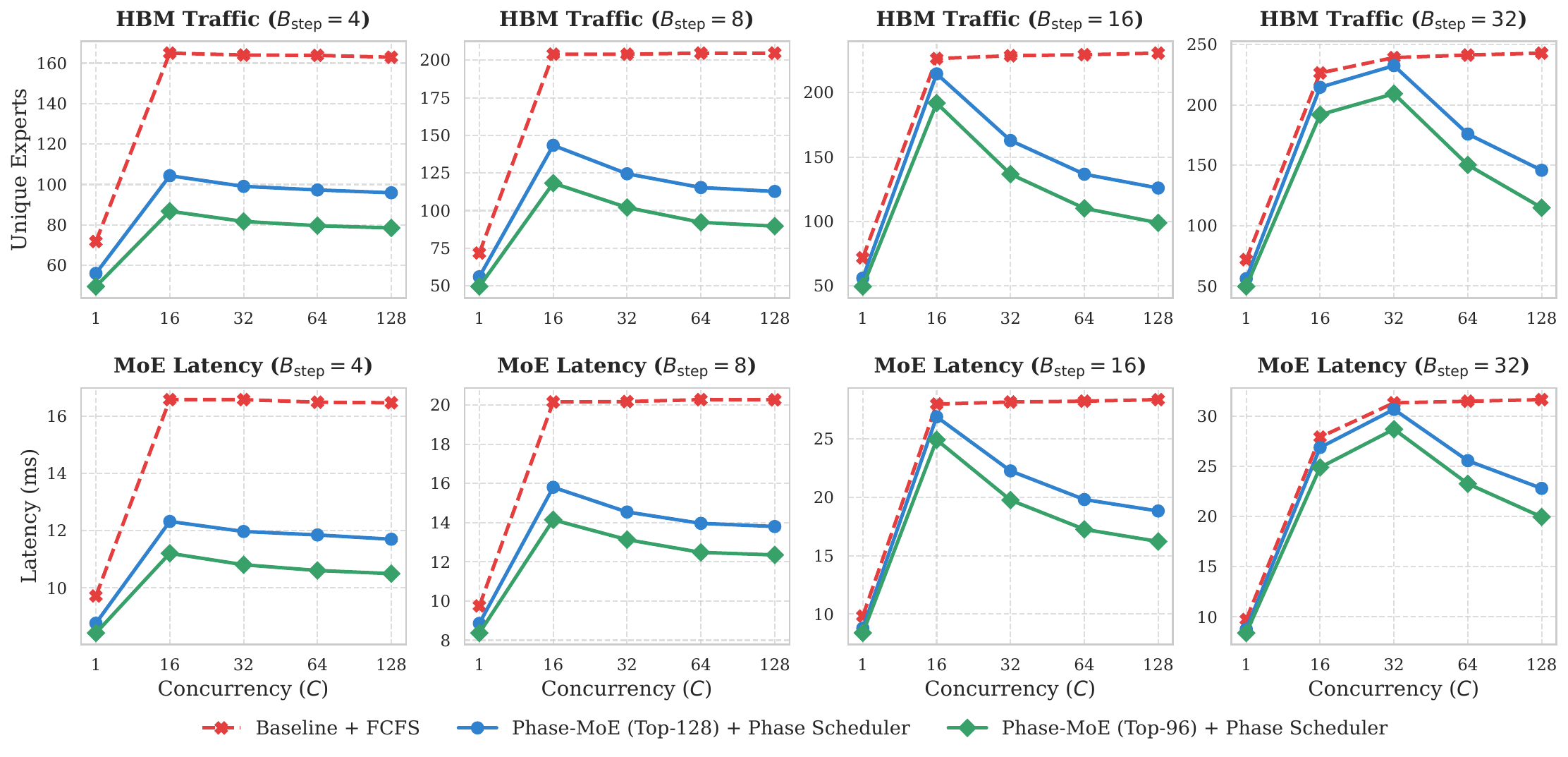}
\caption{\textbf{Comprehensive continuous batching scalability across all execution step batch sizes ($B_{\mathrm{step}} \in \{4, 8, 16, 32\}$) and request concurrencies ($C \in \{1, 16, 32, 64, 128\}$).} 
\textbf{Top row:} Number of unique expert weights fetched from High-Bandwidth Memory (HBM) per forward pass during iterative block decoding. 
\textbf{Bottom row:} Corresponding mean MoE kernel execution latency in milliseconds. 
Across all step batch sizes, the unconstrained baseline quickly saturates global memory bandwidth as concurrency scales, whereas Phase-MoE with the Phase Scheduler consistently bounds support sparsity and maintains flat latency profiles as concurrency increases.}
\label{fig:appendix_full_scaling_2x4}
\end{figure}

\begin{figure}[htbp]
\centering
\includegraphics[width=\textwidth]{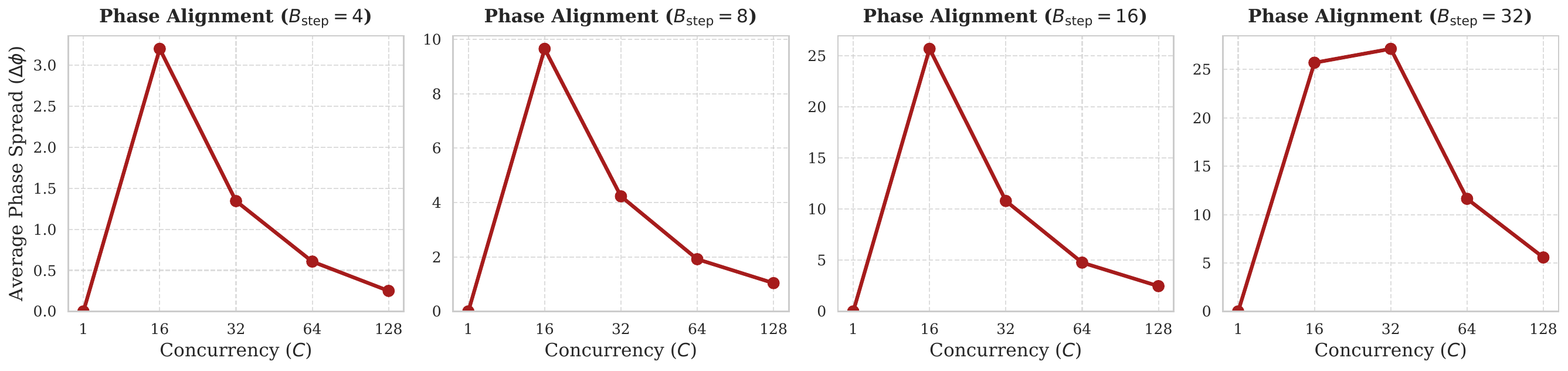}
\caption{\textbf{Phase Scheduler Alignment Dynamics across Batch Scales.} 
Mean phase spread ($\Delta\phi = \max(\phi) - \min(\phi)$) within concurrently executed decode batches across request concurrencies ($C \in \{1, 16, 32, 64, 128\}$) and execution step batch sizes ($B_{\mathrm{step}} \in \{4, 8, 16, 32\}$). 
At $C=1$, $\Delta\phi$ is trivially zero. At low concurrency ($C=16$), the scheduler is forced to batch across wide temporal gaps to maintain throughput. As concurrency scales ($C \to 128$), the richer request candidate pool enables the sliding-window scheduler to achieve tight phase clustering ($\Delta\phi \to 0$), directly translating training-time Phase-Constrained MoE bounds into near-optimal HBM bandwidth savings during inference.}
\label{fig:appendix_phase_spread_scaling}
\end{figure}

\begin{table}[t]
\centering
\scriptsize
\caption{\textbf{Comprehensive Continuous Batching Simulation} (Total Expert Pool $N=256$). Detailed evaluation from our standalone concurrency-scaling sweep (separate from the $C=64$ competitor-evaluation sweep in Tables~\ref{tab:competitor_performance}--\ref{tab:competitor_pa_matched}) comparing the unconstrained Baseline, Phase-MoE (Top-128), and Phase-MoE (Top-96) across all execution batch step sizes ($B_{\mathrm{step}} \in \{4, 8, 16, 32\}$) and request concurrencies ($C \in \{16, 32, 64, 128\}$) under First-Come-First-Serve (FCFS) and Phase Scheduler (PS) dispatch. Here, $\Delta\phi$ denotes the mean phase spread (the maximum gap in block mask density among concurrently batched sequences), \textit{Experts} ($U$) represents the mean number of unique expert weights transferred from HBM to SRAM per forward step, and \textit{Lat.} (Latency) is the mean MoE kernel execution time in milliseconds (ms). \textbf{Bold} and \underline{underline} denote the best and second-best results for memory traffic and latency within each $(C, B_{\mathrm{step}})$ setting, respectively. The configuration $B_{\mathrm{step}}=32$ at $C=16$ is omitted (--) as concurrency is strictly lower than the execution step batch size.}
\label{tab:appendix_continuous_batching_full}
\setlength{\tabcolsep}{3.2pt}
\begin{tabular}{lllcccccccccccc}
\toprule
& & & \multicolumn{3}{c}{\textbf{$B_{\mathrm{step}}=4$}} & \multicolumn{3}{c}{\textbf{$B_{\mathrm{step}}=8$}} & \multicolumn{3}{c}{\textbf{$B_{\mathrm{step}}=16$}} & \multicolumn{3}{c}{\textbf{$B_{\mathrm{step}}=32$}} \\
\cmidrule(lr){4-6} \cmidrule(lr){7-9} \cmidrule(lr){10-12} \cmidrule(lr){13-15}
\textbf{$C$} & \textbf{Model} & \textbf{Sched.} & $\Delta\phi$ & \textbf{Experts} & \textbf{Lat.} & $\Delta\phi$ & \textbf{Experts} & \textbf{Lat.} & $\Delta\phi$ & \textbf{Experts} & \textbf{Lat.} & $\Delta\phi$ & \textbf{Experts} & \textbf{Lat.} \\
\midrule
\multirow{6}{*}{16} 
& Baseline & FCFS & 19.28 & 164.95 & 16.57 & 24.37 & 203.98 & 20.17 & 26.61 & 226.40 & 28.01 & -- & -- & -- \\
&  & PS   & 3.27 & 153.82 & 15.80 & 10.02 & 194.59 & 19.44 & 26.61 & 226.40 & 27.97 & -- & -- & -- \\
\cmidrule{2-15}
& Top-128 & FCFS  & 18.05 & 139.99 & 14.77 & 23.50 & 187.86 & 19.01 & 25.45 & 214.53 & \underline{26.90} & -- & -- & -- \\
&  & PS    & 3.23 & \underline{104.31} & \underline{12.32} & 9.90 & \underline{143.37} & \underline{15.78} & 25.45 & \underline{214.53} & 27.02 & -- & -- & -- \\
\cmidrule{2-15}
& Top-96  & FCFS  & 18.71 & 127.25 & 13.85 & 23.70 & 168.81 & 17.55 & 24.99 & 191.80 & 24.85 & -- & -- & -- \\
&   & PS    & 3.09 & \textbf{86.76} & \textbf{11.21} & 9.03 & \textbf{118.24} & \textbf{14.13} & 24.99 & \textbf{191.80} & \textbf{24.85} & -- & -- & -- \\
\midrule
\multirow{6}{*}{32} 
& Baseline & FCFS & 19.42 & 163.99 & 16.57 & 24.53 & 203.92 & 20.17 & 27.47 & 228.56 & 28.18 & 27.93 & 239.15 & 31.34 \\
&  & PS   & 1.36 & 151.87 & 15.68 & 4.38 & 190.81 & 19.25 & 11.25 & 219.76 & 27.42 & 27.93 & 239.15 & 31.33 \\
\cmidrule{2-15}
& Top-128 & FCFS  & 18.73 & 141.59 & 14.93 & 24.37 & 191.02 & 19.19 & 26.87 & 221.31 & 27.61 & 27.03 & 232.45 & 30.76 \\
&  & PS    & 1.33 & \underline{99.06} & \underline{11.97} & 4.08 & \underline{124.48} & \underline{14.59} & 10.93 & \underline{162.81} & \underline{22.21} & 27.03 & \underline{232.45} & 30.69 \\
\cmidrule{2-15}
& Top-96  & FCFS  & 18.84 & 126.68 & 13.96 & 24.40 & 172.01 & 17.85 & 26.82 & 200.31 & 25.68 & 26.39 & 209.21 & \textbf{28.61} \\
&   & PS    & 1.34 & \textbf{81.72} & \textbf{10.81} & 4.23 & \textbf{102.05} & \textbf{13.11} & 10.23 & \textbf{136.69} & \textbf{19.77} & 26.39 & \textbf{209.21} & \underline{28.71} \\
\midrule
\multirow{6}{*}{64} 
& Baseline & FCFS & 19.12 & 163.84 & 16.48 & 24.91 & 204.67 & 20.20 & 28.01 & 229.38 & 28.27 & 29.11 & 241.25 & 31.50 \\
&  & PS   & 0.63 & 151.13 & 15.63 & 2.00 & 187.76 & 19.02 & 5.02 & 215.92 & 26.99 & 11.97 & 235.25 & 31.07 \\
\cmidrule{2-15}
& Top-128 & FCFS  & 19.11 & 142.94 & 15.08 & 24.85 & 192.90 & 19.33 & 27.64 & 225.21 & 27.93 & 28.56 & 239.46 & 31.35 \\
&  & PS    & 0.60 & \underline{97.29} & \underline{11.85} & 1.89 & \underline{115.34} & \underline{13.92} & 4.60 & \underline{136.66} & \underline{19.80} & 11.51 & \underline{175.85} & \underline{25.57} \\
\cmidrule{2-15}
& Top-96  & FCFS  & 18.76 & 126.87 & 13.87 & 24.76 & 173.02 & 17.79 & 27.66 & 204.39 & 26.07 & 28.18 & 218.33 & 29.50 \\
&   & PS    & 0.59 & \textbf{79.62} & \textbf{10.61} & 1.87 & \textbf{92.20} & \textbf{12.52} & 4.70 & \textbf{110.19} & \textbf{17.25} & 11.41 & \textbf{150.24} & \textbf{23.27} \\
\midrule
\multirow{6}{*}{128} 
& Baseline & FCFS & 19.51 & 162.92 & 16.46 & 24.97 & 204.67 & 20.14 & 28.35 & 230.60 & 28.40 & 29.68 & 242.84 & 31.66 \\
&  & PS   & 0.26 & 149.97 & 15.59 & 1.05 & 187.65 & 19.07 & 2.62 & 214.87 & 26.96 & 6.03 & 232.58 & 30.80 \\
\cmidrule{2-15}
& Top-128 & FCFS  & 19.41 & 142.86 & 14.99 & 24.89 & 192.37 & 19.28 & 28.03 & 226.94 & 28.06 & 29.34 & 243.05 & 31.69 \\
&  & PS    & 0.24 & \underline{95.90} & \underline{11.70} & 1.04 & \underline{112.73} & \underline{13.74} & 2.48 & \underline{125.94} & \underline{18.76} & 5.63 & \underline{145.79} & \underline{22.81} \\
\cmidrule{2-15}
& Top-96  & FCFS  & 19.14 & 127.44 & 13.92 & 24.93 & 172.65 & 17.78 & 28.16 & 206.97 & 26.23 & 29.15 & 223.41 & 29.98 \\
&   & PS    & 0.25 & \textbf{78.50} & \textbf{10.50} & 1.03 & \textbf{89.65} & \textbf{12.38} & 2.32 & \textbf{98.96} & \textbf{16.23} & 5.06 & \textbf{114.78} & \textbf{19.96} \\
\bottomrule
\end{tabular}
\end{table}

\begin{table}[htbp]
\centering
\small
\caption{\textbf{Continuous Batching Scheduling and Completion Metrics.} Detailed evaluation of sequence Time To Completion (TTC) and scheduling overhead across varying request concurrencies ($C \in \{16, 32, 64, 128\}$) and execution step batch sizes ($B_{\mathrm{step}} \in \{8, 16\}$). \textit{Mean} denotes the average number of forward steps required to fully generate a sequence. \textit{P95} and \textit{P99} reflect the 95th and 99th percentile completion steps, quantifying the tail-end starvation introduced when prioritizing temporal phase alignment over strict First-Come-First-Serve (FCFS) dispatch. \textit{Sched} measures the mean CPU execution overhead (in milliseconds) of the continuous batching dispatch algorithm per step. The results demonstrate that the Phase Scheduler (PS) maintains negligible compute overhead ($<0.1$ ms) while successfully bounding tail latency via its dynamic starvation threshold.}
\label{tab:comprehensive_ttc_metrics}
\resizebox{\textwidth}{!}{
\begin{tabular}{lll rrrr rrrr}
\toprule
& & & \multicolumn{4}{c}{\textbf{$B_{\mathrm{step}}=8$}} & \multicolumn{4}{c}{\textbf{$B_{\mathrm{step}}=16$}} \\
\cmidrule(lr){4-7} \cmidrule(lr){8-11}
\textbf{$C$} & \textbf{Model} & \textbf{Sched.} & \textbf{Mean} & \textbf{P95} & \textbf{P99} & \textbf{Sched} & \textbf{Mean} & \textbf{P95} & \textbf{P99} & \textbf{Sched} \\
\midrule
\multirow{6}{*}{16} 
& \multirow{2}{*}{Baseline} 
  & FCFS & 88.59 & 185.08 & 205.96 & 0.01 & 41.57 & 81.97 & 85.61 & 0.01 \\
& & PS   & 66.76 & 131.43 & 142.53 & 0.01 & 41.57 & 81.97 & 85.61 & 0.01 \\
\cmidrule{2-11}
& \multirow{2}{*}{Top-128}  
  & FCFS & 92.89 & 184.79 & 211.90 & 0.00 & 45.16 & 84.57 & 87.38 & 0.00 \\
& & PS   & 72.00 & 134.27 & 140.94 & 0.01 & 45.16 & 84.57 & 87.38 & 0.01 \\
\cmidrule{2-11}
& \multirow{2}{*}{Top-96}   
  & FCFS & 91.92 & 178.93 & 210.97 & 0.00 & 44.76 & 84.32 & 87.27 & 0.00 \\
& & PS   & 71.14 & 139.92 & 154.32 & 0.01 & 44.76 & 84.32 & 87.27 & 0.01 \\
\midrule
\multirow{6}{*}{32} 
& \multirow{2}{*}{Baseline} 
  & FCFS & 174.78 & 281.52 & 337.75 & 0.01 & 109.98 & 234.04 & 263.91 & 0.01 \\
& & PS   & 138.15 & 253.35 & 303.74 & 0.02 & 79.97 & 151.56 & 169.94 & 0.01 \\
\cmidrule{2-11}
& \multirow{2}{*}{Top-128}  
  & FCFS & 182.41 & 292.09 & 341.20 & 0.01 & 114.57 & 236.24 & 269.89 & 0.01 \\
& & PS   & 146.58 & 271.17 & 331.22 & 0.02 & 89.16 & 173.13 & 179.75 & 0.02 \\
\cmidrule{2-11}
& \multirow{2}{*}{Top-96}   
  & FCFS & 183.13 & 292.58 & 343.60 & 0.01 & 113.29 & 231.53 & 266.55 & 0.01 \\
& & PS   & 144.54 & 267.68 & 335.67 & 0.02 & 84.79 & 152.98 & 177.06 & 0.01 \\
\midrule
\multirow{6}{*}{64} 
& \multirow{2}{*}{Baseline} 
  & FCFS & 347.91 & 506.71 & 539.93 & 0.01 & 222.86 & 363.67 & 410.75 & 0.01 \\
& & PS   & 269.88 & 464.63 & 628.40 & 0.02 & 162.28 & 224.74 & 393.55 & 0.02 \\
\cmidrule{2-11}
& \multirow{2}{*}{Top-128}  
  & FCFS & 362.98 & 522.76 & 557.65 & 0.01 & 231.25 & 375.33 & 411.15 & 0.01 \\
& & PS   & 296.20 & 492.52 & 733.00 & 0.02 & 173.16 & 242.76 & 421.07 & 0.02 \\
\cmidrule{2-11}
& \multirow{2}{*}{Top-96}   
  & FCFS & 361.51 & 517.46 & 558.28 & 0.01 & 229.68 & 370.24 & 412.41 & 0.01 \\
& & PS   & 292.00 & 491.44 & 655.40 & 0.02 & 174.15 & 308.18 & 418.38 & 0.02 \\
\midrule
\multirow{6}{*}{128} 
& \multirow{2}{*}{Baseline} 
  & FCFS & 703.83 & 976.75 & 1009.89 & 0.03 & 455.09 & 656.45 & 697.37 & 0.03 \\
& & PS   & 507.17 & 704.00 & 972.59 & 0.05 & 338.12 & 590.80 & 879.06 & 0.05 \\
\cmidrule{2-11}
& \multirow{2}{*}{Top-128}  
  & FCFS & 733.38 & 1016.35 & 1053.49 & 0.03 & 470.00 & 673.45 & 716.50 & 0.03 \\
& & PS   & 554.73 & 741.00 & 1312.49 & 0.05 & 354.23 & 588.60 & 922.52 & 0.05 \\
\cmidrule{2-11}
& \multirow{2}{*}{Top-96}   
  & FCFS & 729.73 & 1007.30 & 1044.83 & 0.03 & 467.84 & 669.85 & 712.53 & 0.03 \\
& & PS   & 563.87 & 903.45 & 1445.64 & 0.05 & 349.54 & 580.25 & 703.50 & 0.05 \\
\bottomrule
\end{tabular}
}
\end{table}

This section provides the complete empirical results from our continuous batching simulation engine, expanding upon the summarized findings in Section~\ref{subsec:continuous_batching}. We evaluate the unconstrained Baseline, Phase-MoE (Top-128), and Phase-MoE (Top-96) across an exhaustive grid of active request concurrencies ($C \in \{16, 32, 64, 128\}$) and execution step batch sizes ($B_{\mathrm{step}} \in \{4, 8, 16, 32\}$).

\subsection{Scaling Dynamics and Memory Traffic}
\label{subsec:app_scaling_memory_traffic}
Table~\ref{tab:appendix_continuous_batching_full} and Figure~\ref{fig:appendix_full_scaling_2x4} illustrate the Expert Explosion under continuous batching. As the execution batch size $B_{\mathrm{step}}$ increases, the baseline model under first-come-first-served (FCFS) scheduling accesses an increasing fraction of the expert pool. For instance, at concurrency $C=128$ and batch size $B_{\mathrm{step}}=32$, it fetches an average of 242.84 unique experts per step ($\approx 95\%$ of the total pool), driving the MoE kernel latency to a prohibitive 31.66 ms. 

In contrast, combining Phase-MoE (Top-96) with the Phase Scheduler reduces this average to 114.78 distinct experts per step at the same concurrency and batch size. The scheduler uses a sliding-window mechanism (see Section~\ref{subsec:sliding_window_dispatch}) to group requests with similar denoising phases, narrowing the phase spread ($\Delta\phi$) and promoting expert reuse across requests.

\subsection{Phase Spread Alignment Dynamics (\texorpdfstring{$\Delta\phi$}{Delta phi})}
\label{subsec:app_phase_spread_alignment}
For each batch $\mathcal E$ we compute the difference between the largest and smallest denoising phases,
\[
\Delta\phi = \max_{m\in\mathcal E}\phi_m - \min_{m\in\mathcal E}\phi_m.
\]
Figure~\ref{fig:appendix_phase_spread_scaling} gives the mean of $\Delta\phi$ as a function of $C$ for several values of $B_{\mathrm{step}}$. With FCFS scheduling, the mean spread varies little with $C$ and ranges from about $19$ to $29$ over the batch sizes considered.
For the Phase Scheduler, the effect of $C$ is particularly clear if we fix $B_{\mathrm{step}}=8$. At $C=16$, we must take at least half the sequences in the decoding queue $\mathcal Q_{\mathrm{dec}}$ to fill a batch. As $C$ increases, we have more sequences to choose from and can generally find eight in a narrower phase interval. The mean spread decreases from $9.03$ at $C=16$ to $1.03$ at $C=128$. Keeping $C=128$ and taking only four sequences at a time, we obtain a mean spread of $0.25$.

\subsection{Compute--Memory Queue Dynamics: Phase 0 vs. Phase \texorpdfstring{$>0$}{>0}}
\label{subsec:app_compute_memory_queues}
We use the compute queue $\mathcal Q_{\mathrm{comp}}$ for prompt prefill and chunked block commitment ($\phi=0$) and the decoding queue $\mathcal Q_{\mathrm{dec}}$ for iterative denoising ($\phi>0$). The former operations are typically compute-bound and the latter memory-bound. We give strict, non-preemptive priority to Phase~0. Once the current step is complete, we serve $\mathcal Q_{\mathrm{comp}}$ whenever it is nonempty.
Can this priority starve the decoding queue? In our experiments, the scheduler returned to decoding after short intervals spent in Phase~0. Indeed, we typically take several denoising steps per block and commit the block only once. Our end-to-end measurements of the time to completion (TTC) include the time spent waiting for Phase~0 requests to be served.

\textbf{Theoretical Livelock and Concurrency Bounds.} A theoretical concern with prioritizing the compute-bound queue ($\mathcal{Q}_{\text{comp}}$) is the risk of livelock: under unconstrained, infinite arrivals, continuous Phase 0 prefill requests could perpetually starve the iterative decoding queue ($\mathcal{Q}_{\text{dec}}$), rendering the starvation threshold $\tau$ ineffective. 

However, this worst-case scenario is prevented by the system's concurrency mechanisms. In our continuous batching environment (and standard production serving engines), the global active request concurrency $C$ is strictly bounded by KV-cache memory capacity. A new Phase 0 request can only enter the system when an active sequence finishes generation, emits an EOS token, and releases its resources. Because sequence completion strictly requires iterative progression through the memory-bound $\mathcal{Q}_{\text{dec}}$, the arrival of new Phase 0 requests is causally gated by the throughput of Phase $>0$. Consequently, $\mathcal{Q}_{\text{comp}}$ cannot infinitely self-sustain; it naturally drains and yields execution back to $\mathcal{Q}_{\text{dec}}$ without requiring complex preemption logic or chunked multiplexing.

\subsection{Starvation, Tail Latency, and Completion Dynamics}
\label{subsec:app_starvation_tail_latency}
Deviating from strict FCFS dispatch naturally introduces the risk of tail-end sequence starvation. Table~\ref{tab:comprehensive_ttc_metrics} tracks the Time To Completion (TTC)—measured in forward steps—alongside the 95th (P95) and 99th (P99) percentiles to quantify this effect. 

First, because different checkpoints exhibit distinct generation trajectories---specifically, in our H100 end-to-end workload ($C=128, B_{\mathrm{step}}=8$, Table~\ref{tab:e2e_h100_telemetry}), the Phase-MoE checkpoints generate $\sim$19.5\% more total real output tokens across the workload than the Baseline ($45.5\text{k--}47.1\text{k}$ vs.\ $39.0\text{k}$ tokens) with slightly lower accepted tokens per forward step ($10.4\text{--}10.9$ vs.\ $11.9$)—absolute per-request completion steps and latencies should be compared \textit{within} the same checkpoint (FCFS vs.\ PS) rather than across distinct checkpoints, while system throughput is evaluated in wall-clock output tokens per second ($\mathrm{TPS}_{\mathrm{wall}}$).

Holding the checkpoint fixed ($\text{FCFS} \to \text{PS}$), the Phase Scheduler reduces mean completion steps across all configurations in Table~\ref{tab:comprehensive_ttc_metrics} and lowers mean wall-clock request latency on H100 by \textbf{4.4\%} for \textit{Top-128} ($38.54 \to 36.85$~s) and \textbf{6.8\%} for \textit{Top-96} ($38.23 \to 35.62$~s), while boosting end-to-end system throughput by \textbf{12.8\%} ($161.26 \to 181.85\text{ TPS}_{\mathrm{wall}}$) and \textbf{13.3\%} ($161.99 \to 183.53\text{ TPS}_{\mathrm{wall}}$), respectively (Table~\ref{tab:e2e_h100_telemetry}). However, clustering requests by mask density introduces an explicit \textbf{mean-versus-tail latency trade-off}: minority-phase requests wait in $\mathcal{Q}_{\text{dec}}$ until aligned or released by the starvation trigger $\tau$. Holding the checkpoint fixed at $C=128, B_{\mathrm{step}}=8$, switching from FCFS to PS reduces MoE kernel latency by 30.4\% on A100 ($17.78 \to 12.38$~ms for Top-96; 28.7\% from $19.28 \to 13.74$~ms for Top-128) and by 24.0\% / 22.3\% on H100, which improves mean latency and system throughput but does not fully neutralize queuing delays at the extreme tail. Specifically, P99 step counts rise (e.g., $1044.83 \to 1445.64$ steps for Top-96 in Table~\ref{tab:comprehensive_ttc_metrics}), corresponding to a bounded wall-clock P99 request latency increase of \textbf{+11.2\%} ($54.97 \to 61.15$~s) for \textit{Top-128} and \textbf{+20.1\%} ($54.67 \to 65.67$~s) for \textit{Top-96} (Table~\ref{tab:e2e_h100_telemetry}). While the starvation threshold $\tau$ (Algorithm~\ref{alg:phase_aware_scheduler}) does not enforce a hard deterministic cap when multiple requests exceed $\tau$ simultaneously, it prevents unbounded starvation while allowing practitioners to tune $\tau_0$ between system throughput and P99 tail latency.

\subsection{Scheduling Computational Overhead}
\label{subsec:app_scheduling_overhead}
Finally, as reported in Table~\ref{tab:comprehensive_ttc_metrics}, the computational overhead of the Phase Scheduler sliding-window algorithm is negligible. Even at the maximum tested concurrency ($C=128$), the dispatch logic executes in $\le 0.05$ ms on the CPU, which is entirely masked by the asynchronous GPU execution of the $>10$ ms MoE kernels.

\section{Ablation Studies and Analysis}
\label{sec:ablation_studies}

To isolate the contributions of our proposed architecture, we conduct extensive diagnostic ablations on the Phase-MoE training curriculum, routing constraints, and structural dynamics. Unless otherwise specified, all curriculum and dynamics ablations are evaluated using the Phase-MoE (Top-128) configuration to provide a consistent baseline. To maintain clarity, all downstream generative evaluations are reported on the final Supervised Fine-Tuning (SFT) checkpoints, while the memory traffic metric (Unique Experts $U$) is extracted from continuous batching simulations under production constraints ($C=128, B_{\mathrm{step}}=8$). The consolidated results are presented in Table~\ref{tab:ablation_master}.

\begin{table}[ht]
\centering
\caption{\textbf{Ablation of Phase-MoE Components.} Evaluating the impact of pruning constraints, training curriculum, and routing dynamics. Unless explicitly stated otherwise, curriculum and dynamic ablations utilize the Top-128 configuration. Downstream metrics are measured on the final SFT checkpoints. Unique Experts ($U$) represent average HBM traffic per forward step under continuous batching ($C=128, B_{\mathrm{step}}=8$).}
\label{tab:ablation_master}
\resizebox{\textwidth}{!}{
\begin{tabular}{ll ccccc}
\toprule
\multicolumn{2}{c}{\textbf{Model Configuration}} & \multicolumn{4}{c}{\textbf{Downstream Capabilities (SFT)}} & \textbf{System} \\
\cmidrule(lr){1-2} \cmidrule(lr){3-6} \cmidrule(lr){7-7}
\textbf{Variant} & \textbf{Routing Dynamics} & \textbf{ARC-C} & \textbf{MMLU} & \textbf{GSM8K} & \textbf{IFEval} & \textbf{Experts} ($U$) \\
\midrule
\multicolumn{7}{l}{\textit{Baselines \& Primary Models}} \\
\midrule
Baseline (Unconstrained) & Standard Top-K & 0.861 & 0.666 & 0.588 & 0.543 & 204.67 \\
Top-128 (Ours) & Soft $\to$ Hard + Blur + Center & 0.845 & 0.631 & 0.553 & 0.493 & 112.73 \\
Top-96 (Ours) & Soft $\to$ Hard + Blur + Center & 0.834 & 0.620 & 0.524 & 0.468 & 89.65 \\
\midrule
\multicolumn{7}{l}{\textit{Ablations: Block Size ($B$) Dynamics}} \\
\midrule
Top-128 ($B=16$) & Soft $\to$ Hard + Blur + Center & 0.841 & 0.628 & 0.548 & 0.488 & 114.20 \\
Top-128 ($B=64$) & Soft $\to$ Hard + Blur + Center & 0.838 & 0.625 & 0.545 & 0.485 & 111.45 \\
\midrule
\multicolumn{7}{l}{\textit{Ablations: Phase 0 (Prefill) Constraints}} \\
\midrule
Constrained Phase 0 (Top-128) & Hard constraint applied to $\phi=0$ & 0.764 & 0.531 & 0.392 & 0.365 & 111.90 \\
Constrained Phase 0 (Top-196) & Hard constraint applied to $\phi=0$ & 0.848 & 0.639 & 0.562 & 0.502 & 162.35 \\
\midrule
\multicolumn{7}{l}{\textit{Ablations: Sparsity Limits}} \\
\midrule
Top-64 (Extreme Pruning) & Soft $\to$ Hard + Blur + Center & 0.772 & 0.565 & 0.385 & 0.340 & 62.15 \\
\midrule
\multicolumn{7}{l}{\textit{Ablations: Curriculum \& Dynamics}} \\
\midrule
Direct Hard Mask (Top-128) & Static Top-128 (No Soft Stage) & 0.720 & 0.505 & 0.305 & 0.283 & 115.10 \\
Direct Hard Mask (Top-96) & Static Top-96 (No Soft Stage) & 0.705 & 0.452 & 0.250 & 0.212 & 89.85 \\
No Mean-Centering & Soft $\to$ Hard + Blur (No Center) & 0.785 & 0.550 & 0.435 & 0.405 & 88.50 \\
No Gaussian Blur & Soft $\to$ Hard (No Blur) + Center & 0.825 & 0.610 & 0.515 & 0.455 & 148.32 \\
Moderate Load Balancing & Soft $\to$ Hard ($\lambda_{\mathrm{lb}}=2\text{e-}3, \lambda_{\mathrm{spec}}=1\text{e-}3$) & 0.821 & 0.608 & 0.518 & 0.472 & 116.45 \\
Moderate Specialization & Soft $\to$ Hard ($\lambda_{\mathrm{lb}}=1\text{e-}3, \lambda_{\mathrm{spec}}=2\text{e-}3$) & 0.844 & 0.629 & 0.551 & 0.490 & 112.55 \\
Weak Specialization ($\lambda_{\mathrm{lb}} \gg \lambda_{\mathrm{spec}}$) & Soft $\to$ Hard ($\lambda_{\mathrm{lb}}=2\text{e-}3, \lambda_{\mathrm{spec}}=1\text{e-}4$) & 0.765 & 0.545 & 0.420 & 0.395 & 128.40 \\
Extreme Specialization ($\lambda_{\mathrm{spec}} \gg \lambda_{\mathrm{lb}}$) & Soft $\to$ Hard ($\lambda_{\mathrm{lb}}=1\text{e-}4, \lambda_{\mathrm{spec}}=2\text{e-}3$) & 0.740 & 0.510 & 0.335 & 0.315 & 104.20 \\
\bottomrule
\end{tabular}
}
\end{table}

\subsection{Metrics Formulation}
\label{app:ablation_metrics}
To rigorously quantify routing health, we formally define two internal telemetry metrics utilized in our analysis:

\textbf{1. Phase Max Violation (\texttt{phase\_max\_vio}):} Adapted from auxiliary-loss-free balancing literature~\citep{wang2024auxiliary}, we compute load balance strictly within the active expert pool of a given denoising phase $\phi$. Let $L_{\phi, j}$ be the number of tokens assigned to expert $j$ at phase $\phi$, and $\mathcal{C}_\phi$ be the active support set. The ideal mean load is $\bar{L}_{\phi, \cdot} = \frac{1}{|\mathcal{C}_\phi|} \sum_{j \in \mathcal{C}_\phi} L_{\phi, j}$. The maximum violation for phase $\phi$ is:
\begin{equation}
    \mathrm{MaxVio}_\phi = \max_{j \in \mathcal{C}_\phi} \frac{|L_{\phi, j} - \bar{L}_{\phi, \cdot}|}{\bar{L}_{\phi, \cdot}}
\end{equation}
The global \texttt{phase\_max\_vio} metric reported during training is the token-weighted average of $\text{MaxVio}_\phi$ across all phases and layers.

\textbf{2. Specialization Intensity (\texttt{spec\_intensity}):} We quantify the degree to which an expert's preference shifts across the denoising trajectory by computing the standard deviation of its bias across the phase dimension. For the bias matrix $M \in \mathbb{R}^{(B+1) \times N}$:
\begin{equation}
    \mathrm{SpecIntensity} = \frac{1}{N} \sum_{j=1}^N \sqrt{ \frac{1}{B} \sum_{\phi=1}^B M_{\phi, j}^2 }
\end{equation}
Note that because the active-phase bias submatrix $M_{>0,:}$ is double-mean-centered (as shown in Appendix~\ref{app:routing_dynamic}), the expert-wise mean over active phases $\frac{1}{B}\sum_{\phi=1}^B M_{\phi, j}$ is strictly zero, simplifying the standard deviation. A higher intensity indicates highly disjoint expert utilization across time.

\subsection{Impact of Parallel Block Size (\texorpdfstring{$B$}{B}) and Phase Granularity}
\label{app:ablation_block_size}

The parallel block size $B$ directly dictates the number of discrete denoising phases ($B+1$) the model traverses, which in turn defines the temporal granularity of our Phase-Constrained MoE router. Consistent with the architectural sweet-spot identified in the base LLaDA 2.0 models, we find that $B=32$ provides the optimal balance. Deviating to $B=16$ or $B=64$ introduces slight performance degradations, partially driven by how the router allocates expert pools across time.

\textbf{Coarse Granularity ($B=16$):} At $B=16$, the denoising trajectory is compressed into just 17 phases. Consequently, each phase encompasses a much wider variance in mask density. This creates a \textit{bigger box} of expert pools, forcing the router to generalize its subset of $K_{\mathrm{hard}}$ experts over a broader range of temporal semantics. This slight loss of temporal sharpness marginally degrades reasoning accuracy (e.g., GSM8K drops from $0.553$ to $0.548$) and slightly inflates batch-level memory traffic ($U \approx 114.20$) because the broader phase bins limit the scheduler's ability to perfectly align temporally identical sequences.

\textbf{Fine Granularity ($B=64$):} Conversely, $B=64$ expands the trajectory to 65 highly granular phases. Ordinarily, slicing the temporal dimension this finely risks severe expert fragmentation, as the router might struggle to allocate sufficient capacity to hyper-specific intermediate phases. However, our architecture avoids catastrophic collapse thanks to the 1D Gaussian blur applied during the Soft Shaping stage (Section~\ref{subsec:two_stage_optimization}). The blur mathematically binds adjacent, fine-grained phases together, creating a continuous-like, overlapping expert pool that drifts along the denoising trajectory. As a result, the model suffers only a minor drop in generative metrics (IFEval drops to $0.485$), while the extreme phase granularity allows the Phase Scheduler to achieve tight clustering, maintaining a low memory traffic footprint ($U \approx 111.45$).

\subsection{Effect of Constraining the Router at Phase~0}
\label{app:ablation_phase0}

In our Top-128 model, the router selects $k$ experts per token from a pool of $128$ candidates at each denoising phase. During prompt prefill and block commitment ($\phi=0$), it selects them from all $N=256$ experts. We refer to the latter choice as \emph{Phase~0 isolation} (Section~\ref{subsec:architectural_formulation}). During prefill, many tokens can share the cost of reading the weights of an expert from HBM, whereas during denoising we may read the same weights for only a few tokens. Prefill is thus typically compute-bound and denoising memory-bound.

To study the effect of Phase~0 isolation, we reduce $|\mathcal C_0|$ from $256$ to $128$, keeping $|\mathcal C_\phi|=128$ for all $\phi>0$. We observe in Table~\ref{tab:ablation_master} that the mean number $U$ of distinct experts per layer and step changes little, from $112.73$ to $111.90$. The difference in accuracy is much more pronounced. The score on GSM8K decreases from $0.553$ to $0.392$ and that on MMLU from $0.631$ to $0.531$. A possible explanation is that we reuse the keys and values computed at Phase~0 each time we attend to the prompt or to a previously generated block. Restricting the choice of experts when encoding this context may thus affect all subsequent denoising steps.

We next increase the pool size to $196$ at all phases. The scores are then slightly higher than those of our original Top-128 model, by less than one percentage point on each of the four tasks. This gain comes at the cost of reading more expert weights during denoising. Indeed, for $C=128$ and $B_{\mathrm{step}}=8$, we obtain $U=162.35$ with Top-196 and $U=112.73$ with Top-128. Our Top-128 model thus uses $30.6\%$ fewer distinct experts per denoising step while retaining access to all experts at Phase~0. In the memory-bound regime, we expect the corresponding reduction in HBM traffic to lower the MoE kernel latency and improve throughput.

\subsection{Impact of Pruning Aggressiveness (Support Sparsity Lower Bound)}
\label{app:ablation_sparsity}
As demonstrated in Section~\ref{sec:experiments}, capping the phase-localized expert pool at $K_{\mathrm{hard}}=128$ or $K_{\mathrm{hard}}=96$ yields optimal system throughput without catastrophically degrading the generative priors inherited from the AR base model. However, attempting to aggressively prune the support set further triggers a sharp performance cliff. 

The \textit{Top-64} variant exhibits severe semantic collapse, particularly in reasoning-heavy benchmarks requiring complex multi-step planning, such as GSM8K (dropping from 0.588 in the baseline to 0.385) and IFEval instruction following (dropping from 0.543 to 0.340). This establishes an empirical lower bound for viable support sparsity. It indicates that while discrete diffusion models exhibit strong temporal specialization along the denoising trajectory, preserving a minimum threshold of diverse expert capacity per phase remains mathematically essential for accurate syntactic formulation and logical reasoning.

\subsection{Soft-to-Hard Curriculum vs. Static Initialization}
\label{app:ablation_curriculum}
A natural structural question is whether the complex Stage 1 (Soft Shaping) curriculum is necessary, or if the model could simply be initialized with a rigid Top-$k$ phase mask from step zero. To evaluate this, we initialized the \textit{Direct Hard Mask} variants (both Top-128 and Top-96) by passing a sample of the training corpus through the base AR model and locking the top $K$ experts per phase based on pure activation frequencies prior to training. 

Because the base AR checkpoint lacks any temporal diffusion dynamics upon initialization, the correlation between denoising phases and expert activations is naturally near zero. Consequently, enforcing a static hard boundary prematurely locks tokens out of optimal experts precisely as the diffusion process attempts to learn temporal specialization. The router thrashes against these hard boundaries, reflected in a severe degradation of the load balancing metric—\texttt{phase\_max\_vio} surges to $\sim$7.68, compared to 1.14 in the soft-curriculum counterpart. This structural lock-in cripples the model's ability to utilize its parameters effectively, resulting in a broad degradation across all generative metrics (e.g., GSM8K drops to 0.250 in Direct Hard Top-96 vs. 0.524 in Soft-to-Hard Top-96).

\subsection{Routing Dynamics: Mean-Centering and Routing Domination}
\label{app:ablation_centering}
To isolate the theoretical guarantees proposed in Appendix~\ref{app:routing_dynamic}, we ablate the mathematical constraints applied during Soft Shaping. 

Removing the double mean-centering operation (\textit{No Mean-Centering}) removes the zero-sum constraint from the leaky integrator. Because the historical push and pull forces ($\lambda_{\mathrm{lb}}, \lambda_{\mathrm{spec}}$) do not decay, the static temporal bias matrix $M$ grows unboundedly. As training progresses, the magnitude of $M$ rapidly outscales the dynamic $[0,1]$ gating scores produced by the input tokens. 

Telemetry logs confirm this routing domination: the clamping saturation rate—the percentage of bias values forced against the $\pm 0.4$ clipping threshold—rises almost linearly as training advances, eventually hitting $\sim$57.4\%, compared to just 0.01\% in the properly centered model. This effectively freezes the router's gradient-based learning, rendering it blind to semantic input variations. As a result, downstream knowledge retrieval suffers heavily, with MMLU dropping to 0.550. (Note: This semantic blindness also artificially shrinks the batch-level expert union, dropping $U$ to 88.50, because the router repetitively selects the same static experts regardless of token semantics, destroying representational diversity.)

\subsection{Routing Dynamics: Gaussian Blur and Support Overlap}
\label{app:ablation_blur}
Eliminating the 1D spatial blur ($\mathcal{G}_\sigma$) across the phase dimension (\textit{No Gaussian Blur}) drastically impacts inference hardware efficiency more than raw generative quality. The spatial blur acts as a structural locality constraint, empirically ensuring that adjacent denoising phases ($\phi$ and $\phi \pm 1$) converge toward highly overlapping expert support sets.

Without this blur, adjacent phases learn highly disjoint expert subsets, causing the \texttt{spec\_intensity} to artificially spike. Consequently, even when the Phase Scheduler perfectly clusters contiguous requests during continuous batching ($\Delta\phi \approx 1.03$), the lack of underlying spatial overlap causes the batch-level expert union to explode. As shown in Table~\ref{tab:ablation_master}, the memory traffic ($U$) jumps from 112.73 to 148.32 unique experts per step. This ablation explicitly proves that the Gaussian blur is an essential architectural component, ensuring the support overlap necessary for the Phase Scheduler to safely batch asynchronous sequences.

\subsection{Push vs. Pull: Load Balancing and Specialization Trade-offs}
\label{app:ablation_push_pull}
In Stage 1 (Soft Shaping), the update dynamics are driven by two competing forces: a load-balancing push ($\lambda_{\mathrm{lb}}$) and a phase-specialization pull ($\lambda_{\mathrm{spec}}$). Following standard auxiliary-loss-free balancing practices~\citep{wang2024auxiliary}, our primary models utilize balanced momentum values ($\lambda_{\mathrm{lb}} = \lambda_{\mathrm{spec}} = 0.001$). Testing moderate imbalances reveals that while slightly prioritizing specialization ($\lambda_{\mathrm{spec}}=2\text{e-}3$) yields virtually no difference from the baseline, slightly over-indexing on load balancing ($\lambda_{\mathrm{lb}}=2\text{e-}3$) marginally degrades reasoning (e.g., GSM8K drops to 0.518) because experts specialize less effectively prior to hard pruning. We further ablate extreme imbalances to observe the ultimate tension between utilization and phase-dependence:

\begin{enumerate}
    \item \textbf{Weak Specialization ($\lambda_{\mathrm{lb}} \gg \lambda_{\mathrm{spec}}$):} When load balancing heavily dominates the update step, the router is discouraged from developing natural, data-driven temporal preferences. Consequently, the transition to the hard-pruned stage behaves much like a naive, static hard mask: tokens are forced away from their optimal experts simply to satisfy rigid global load constraints. This suppresses generative performance across all benchmarks. Furthermore, because the experts fail to organically cluster into smooth, overlapping phase pools, the batch-level memory traffic ($U$) becomes moderately bloated ($U \approx 128$) compared to the well-calibrated baseline.
    \item \textbf{Extreme Specialization ($\lambda_{\mathrm{spec}} \gg \lambda_{\mathrm{lb}}$):} Conversely, when the specialization pull overpowers load balancing, the model over-indexes on the temporal phase at the expense of token semantics. The router essentially becomes semantically blind, rigidly assigning experts based almost entirely on the current mask density $\phi$ while disregarding the underlying linguistic content. This semantic collapse cripples reasoning and knowledge retrieval capabilities, driving GSM8K down to 0.335. While the memory footprint remains constrained by the hard pruning mechanism ($U \approx 104$), the severe loss of representational flexibility renders the configuration unusable. 
\end{enumerate}
These findings confirm that phase specialization works best as a structural nudge on top of a well-balanced MoE router, rather than the primary routing objective.

\section{Broader Impacts}
\label{sec:broader_impacts}

Our work focuses on foundational efficiency optimizations for Mixture-of-Experts block diffusion models. The broader societal and ethical considerations of this research are outlined below.

\textbf{Environmental Sustainability and Green AI:} High-concurrency serving of modern large models incurs massive operational energy costs, predominantly driven by repetitive parameter movement across memory hierarchies (HBM to SRAM). By structurally bounding expert activation subsets per denoising phase, Phase-MoE achieves up to a 56.2\% reduction in expert memory fetches and up to 38.5\% faster kernel execution. This substantial reduction in memory bus pressure directly translates to lower power dissipation per generated sequence, promoting environmentally sustainable AI deployment and reducing the carbon footprint of production clusters.

\textbf{Hardware Accessibility and Democratization:} As generative models scale, high memory bandwidth demands typically restrict efficient deployment to top-tier enterprise accelerators. By decoupling memory traffic from batch concurrency, our co-design enables higher sustained throughput under tighter hardware constraints, facilitating broader academic and open-source accessibility.

\textbf{Dual-Use and Downstream LLM Considerations:} While our contribution is strictly architectural and computational, accelerating sequence generation inherently amplifies both beneficial and adversarial applications of generative AI. Cheaper, lower-latency inference could potentially be leveraged to scale automated disinformation campaigns, toxic content synthesis, or spam. We emphasize that Phase-MoE is orthogonal to model safety and does not bypass safety alignment pipelines (such as safety fine-tuning or output filtering). We encourage practitioners deploying accelerated diffusion architectures to integrate robust auditing and runtime guardrails to mitigate misuse.
\end{document}